\documentclass[11pt]{article}
  \usepackage[preprint]{acl}
\usepackage{times}
\usepackage{latexsym}
\usepackage{fontspec}
\usepackage{amsmath,amssymb}
  \usepackage[protrusion=true,expansion=false]{microtype}
\DeclareMathSizes{8.3}{8.3}{6}{5}
\usepackage{graphicx}
\usepackage{booktabs,tabularx,array,makecell,multirow,colortbl}
\usepackage{enumitem}
\usepackage{needspace}
\usepackage{placeins}
\usepackage{etoolbox}
\usepackage{tikz}
\usetikzlibrary{arrows.meta,positioning,calc,fit,backgrounds,patterns,shapes.geometric,matrix}

\makeatletter
\renewcommand{\paragraph}[1]{\par\addvspace{0.9ex plus 0.25ex minus 0.15ex}\noindent\textbf{#1}\hspace{0.7em}\ignorespaces}
\renewcommand{\dbltopfraction}{0.85}
  \usepackage{fancyhdr}
  \renewcommand{\headrulewidth}{0.4pt}
  \renewcommand{\headrule}{\hbox to\headwidth{\color{Hairline}\leaders\hrule height \headrulewidth\hfill}}
  
  \renewcommand{\@makefntext}[1]{\noindent\@makefnmark\,#1}
  \newcommand{\blfootnote}[1]{%
    \begingroup
    \renewcommand\thefootnote{}%
    \renewcommand\@makefntext[1]{\noindent\raggedright ##1}%
    \begin{NoHyper}\footnotetext{#1}\end{NoHyper}%
    \endgroup
  }
  \AtBeginDocument{%
    \patchcmd{\@maketitle}{\vskip 0.125in minus 0.125in}{%
      \vskip -0.20in
      \noindent\includegraphics[height=18pt]{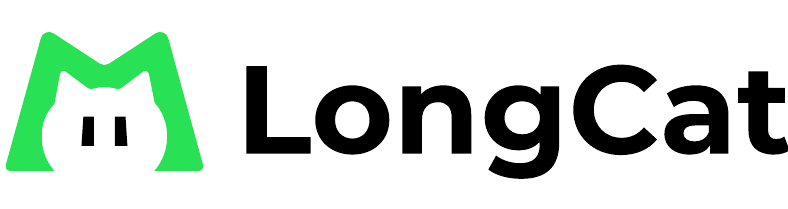}\par
      \vskip 3pt
      \noindent{\color{Hairline}\rule{\textwidth}{0.5pt}}\par
      \vskip 0.13in
    }{}{\PackageError{manuscript}{Failed to patch maketitle for LongCat logo}{}}%
  }%
\makeatother

\definecolor{Ink}{HTML}{182A38}
\definecolor{Muted}{HTML}{53616B}
\definecolor{Hairline}{HTML}{A9B6BF}
\definecolor{RowTint}{HTML}{F1F5F9}

\newcolumntype{Y}{>{\raggedright\arraybackslash}X}

  \hypersetup{pdftitle={LoopExit: Prefill Early Exit with Cache Sharing for Looped Transformers},pdfauthor={Jiayu Qin, Shipeng Bai, You Wu, Hong Liu, Xili Wang, Pingwei Sun, Jianchao Tan, Jiacheng Li, He Zhang, Yifan Lu, Jiaqi Zhang, Kefeng Zhang, Yuchen Xie, Xunliang Cai}}
  \title{LoopExit: Prefill Early Exit with Cache Sharing\\for Looped Transformers}
\author{%
  Jiayu Qin\thanks{Equal contribution.},
  Shipeng Bai\footnotemark[1],
  You Wu,
  Hong Liu,
  Xili Wang,
  Pingwei Sun,
  Jianchao Tan\thanks{Corresponding author.} \\
  \bfseries Jiacheng Li,
  He Zhang,
  Yifan Lu,
  Jiaqi Zhang,
  Kefeng Zhang,
  Yuchen Xie,
  Xunliang Cai \\[0.35em]
  Meituan LongCat Team%
}

\begin{document}
\maketitle
  \thispagestyle{plain}%
  \blfootnote{Contact: {\fontsize{8.0}{9.2}\selectfont\texttt{\{qinjiayu02, tanjianchao02\}@meituan.com}}.}%

\begin{abstract}
Looped Transformers deepen computation without adding parameters by iterating a shared block, yet running every prompt token through all $R$ rounds inflates time to first token while per-round KV caches limit multi-turn concurrency. Many existing remedies either share KV without accelerating prefill or rely on two-stage causal encoder--decoder rewrites rather than the standard Prelude--Core--Coda structure of looped models. We introduce \textbf{LoopExit}, which cuts prefill compute nearly in half and persistent KV by up to half without rewriting the three-stage backbone or adding parameters, exiting prefill midway while keeping all $R$ decoding rounds. During prefill, only the final $w$ tokens enter later Core rounds, combining the exit round's same-layer KV with a width-$w$ local window. Coda pairs with Prelude layers in reverse order, reusing prefix information. Across 144M--770M eight-round dense models, LoopExit lowers decode perplexity by 1.1\%--1.4\% over standard loops. Under matched budgets, it occupies a balanced operating point relative to same-backbone KV-sharing and heterogeneous looped encoder--decoder baselines. On from-scratch 51B KDA and 69B MLA looped MoEs, LoopExit improves four-benchmark averages by +2.78 and +1.33 points over non-loop baselines while closely matching standard loops. Single-request GPU benchmarks deliver 1.61--1.65$\times$ TTFT speedups on MoEs at 8K and 1.92--1.98$\times$ across models at 128K.

\end{abstract}

\begin{figure*}[t]
  \centering
    \setkeys{Gin}{trim=0 5 0 6,clip}%
  \includegraphics[width=0.94\linewidth]{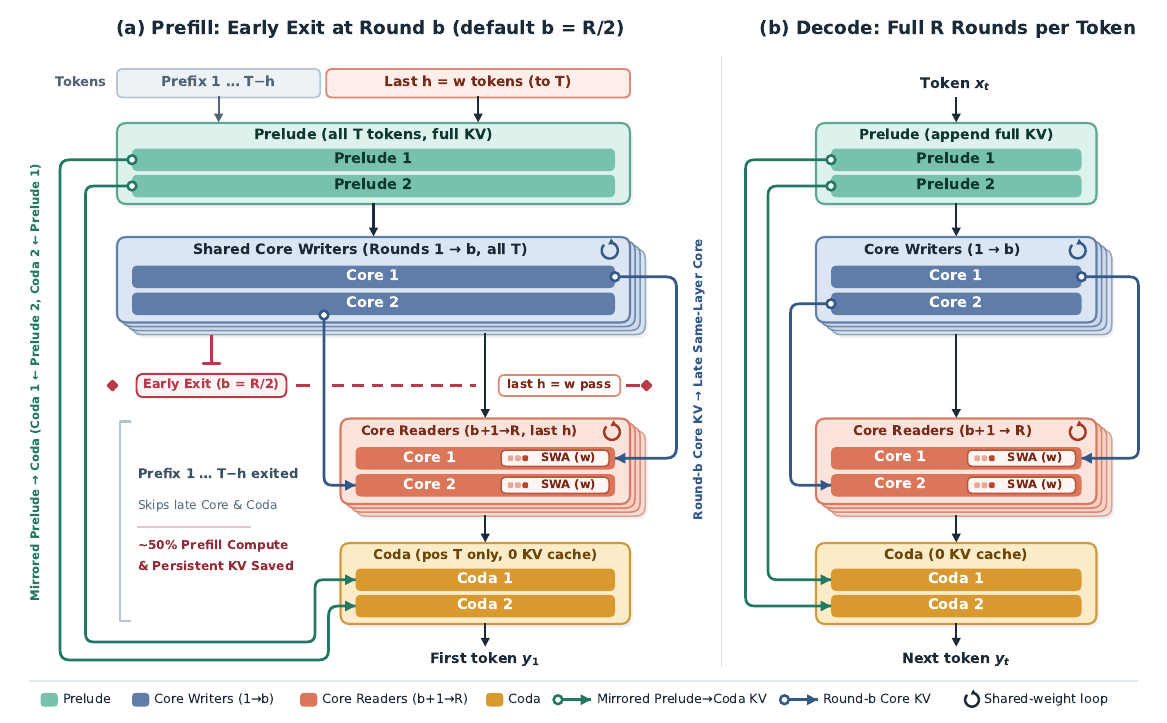}
  \caption{LoopExit (early prefill exit with full $R$-round decode) on a generic looped Transformer (illustrated with 2 Prelude, 2 Core, and 2 Coda layers; applies to any $R$). (a) \textbf{Prefill}: Prelude and Core rounds $1$--$b$ (default $b{=}R/2$) write full-length persistent KV; later Core rounds replay only the last $w$ tokens while jointly attending to shared same-layer round-$b$ KV and a local window, and mirrored Coda reads Prelude KV on the final prompt token only. (b) \textbf{Decode}: runs all $R$ rounds per generated token, with later Core rounds maintaining a width-$w$ local sliding-window KV cache.}
  \label{fig:routes}
\end{figure*}

\section{Introduction}
\label{sec:intro}
Looped Transformers deepen effective computation without adding parameters by repeating a shared block of layers across $R$ rounds~\citep{huginn,parcae}. Modern looped language models largely converge on a three-stage \textbf{Prelude--Core--Coda} architecture: $P$ input Prelude layers, $C$ weight-tied Core layers run for $R$ rounds, and $D$ output Coda layers, yielding total depth $L{=}P{+}CR{+}D$. During prefill, however, standard execution pushes all $T$ prompt tokens through every round and every Coda layer, causing prefill FLOPs and persistent KV cache to scale linearly with $R$ and dominating time-to-first-token (TTFT) and GPU memory capacity in long-context and high-concurrency serving.\looseness=-1

Cross-layer and cross-round KV sharing and compression methods~\citep{cla,kvpath,looplatent,lpt} reduce persistent memory but still push every prompt token through all layers or rounds during prefill, leaving prefill FLOPs unchanged. Heterogeneous causal encoder--decoder (CED) designs instead require rewriting the model into a specialized encoder--decoder architecture: encoder-side recurrence such as YOCO-U~\citep{yocou} and Loop-CED~\citep{loopced} under full matched-round execution leaves all loop rounds on the prefill path, whereas decoder-side recurrence such as LooM~\citep{loom} limits prefix encoding depth and can degrade quality. Jointly halving prefill compute and persistent KV directly on standard Prelude--Core--Coda backbones---without specialized encoder--decoder rewrites---therefore remains open.\looseness=-1

With cross-round KV sharing alone, standard Coda still builds its own KV for every prompt token. We introduce \textbf{LoopExit} (Figure~\ref{fig:routes}) for standard Prelude--Core--Coda architectures: without rewriting the backbone architecture or adding parameters, full prefill halts midway while decoding still runs all $R$ rounds. After exit, late Core rounds jointly attend to shared midpoint same-layer KV and a small local sliding window; in standard softmax attention, mirrored Coda layers read Prelude history directly without storing Coda KV; and prefill replays only a trailing suffix matching the local window, cutting prefill compute nearly in half and persistent KV by up to half.\looseness=-1

\Needspace{3\baselineskip}
We summarize our contributions as follows:
\begin{enumerate}[leftmargin=0pt,labelwidth=1em,itemindent=1.5em,labelsep=.5em,nosep,topsep=0pt]
    \item \textbf{LoopExit for standard looped backbones.} Without rewriting the Prelude--Core--Coda architecture or adding parameters, LoopExit halts prefill midway while keeping all $R$ decode rounds, cutting prefill compute nearly in half and persistent KV cache by up to half.\looseness=-1
    \item \textbf{Deployment rules across recurrence depths and long contexts.} Systematic sweeps across recurrence configurations and 2K--16K contexts establish that midpoint exit balances quality and prefill cost across the three 20-layer configurations, perplexity gains at 4K--16K largely saturate within a fixed 256--512-token local window rather than scaling with prompt length, and matching the replay suffix to the local window keeps truncation error small at the tested lengths.\looseness=-1
    \item \textbf{Cross-scale validation, baseline comparisons, and low-cost retrofit.} From-scratch experiments across 144M--770M dense models and 51B KDA (3.2B active) and 69B MLA (4.4B active) looped MoEs show that LoopExit achieves a favorable efficiency--quality trade-off while preserving the standard looped backbone, and supports adapting pretrained standard-loop checkpoints via continual pretraining.\looseness=-1
    \item \textbf{End-to-end GPU serving validation.} Across 144M--770M dense models and 51B KDA / 69B MLA looped MoEs, single-request TTFT speedups over the standard loops reach 1.92--1.98$\times$ at 128K on system benchmarks, while the 370M model expands fixed-memory concurrency and peak decode throughput at 8K.\looseness=-1
\end{enumerate}

\section{Related Work}
\label{sec:related}
\paragraph{Looped Transformers.}
Since the Transformer~\citep{transformer}, weight-tied recurrence---pioneered by Universal Transformers~\citep{universal_transformer} and ALBERT~\citep{albert}---has decoupled computational depth from parameter count, evolving into three-stage Prelude--Core--Coda architectures across dense and MoE language models~\citep{huginn,parcae,bai2026loopmoe}.

\paragraph{KV Cache Compression, Cross-Layer Sharing, and Local Attention.}
Efforts to reduce KV memory span projection compression (MQA, \citealp{mqa}; GQA, \citealp{gqa}; MLA, \citealp{deepseekv2}), sliding-window attention~\citep{longformer,mistral7b}, and cross-layer or cross-round KV sharing and compression (LCKV, \citealp{lckv}; CLA, \citealp{cla}; KVPath, \citealp{kvpath}; Looped Latent Attention, \citealp{looplatent}; LPT, \citealp{lpt}; TALA, \citealp{tala}; MoR, \citealp{mor}). These lines focus primarily on memory footprint: in looped models, LPT pairs shared round KV with local windows while still running full prefill across all rounds. LoopDuet~\citep{loopduet} cuts Core depth for ordinary tokens but runs Coda at every position.

\paragraph{Heterogeneous Encoder--Decoder Architectures.}
A separate line reduces prefill by restructuring the Transformer into a two-stage causal encoder--decoder (CED) or decoder--decoder architecture, as in YOCO~\citep{yoco} and DeepSeek-V4.1-Flash~\citep{deepseekv41flash}. For non-looped backbones, SwiftKV~\citep{swiftkv} skips late prefill layers by re-projecting KV from earlier hidden states. Recent looped variants explore different loop placements within this split---looping the self-decoder or encoder in YOCO-U~\citep{yocou} and Loop-CED~\citep{loopced}, or looping the decoder over publish-once encoder KV in LooM~\citep{loom}---while the KV variants of MoLT (MoLT-KV and U-MoLT; \citealp{molt}) replace standard cross-round residuals with Mixture-of-Loops Attention (MoLA) over prefix KV. Loop-CED also supports fewer prefill than decoding rounds via stochastic depth. \citet{huang2026fixedpoint} exploit fixed-point convergence for terminal KV sharing and distilled prefill acceleration. By contrast, LoopExit requires no CED rewrite or distillation: building on cross-round KV sharing in standard Prelude--Core--Coda architectures, it decouples Coda and adds bounded short replay to reduce both persistent KV and prefill compute.

\section{LoopExit: Early Prefill Exit for General Looped Transformers}
\label{sec:method}

\subsection{Generic Backbone and Early-Exit KV Mapping}
\label{sec:method-routing}
A generic Prelude--Core--Coda looped Transformer stacks $P$ Prelude blocks, $C$ weight-tied Core blocks iterated for $R$ rounds, and $D$ Coda blocks, yielding effective depth $L{=}P{+}CR{+}D$. We index each Core step by $(r,i)$, denoting the $i$-th Core layer ($i{\in}\{1,\dots,C\}$) in round $r{\in}\{1,\dots,R\}$. On a prompt of length $T$, standard prefill executes $N_{\mathrm{full}}{=}LT$ layer-positions and stores $LTa$ bytes of persistent KV cache, where $a$ is the KV size per token-layer.

If prefill halts at an intermediate round $b{\in}\{1,\dots,R{-}1\}$ while decoding still executes the remaining rounds and Coda, every layer above round $b$ can attend to prefix history only through KV already written at or before round $b$ (Figure~\ref{fig:routes}). LoopExit establishes this boundary without extra parameters or backbone rewrites through two KV-mapping rules.

\paragraph{Deepest-Writer Same-Layer Core KV Mapping.}
Early writer rounds $r{\le}b$ (default midpoint $b{=}R/2$) compute and cache full-length $(K^{(r,i)}, V^{(r,i)})$ for every Core layer $i{\in}\{1,\dots,C\}$. Every late reader step $(r,i)$ ($r{>}b$) then reads distant KV uniformly from the matching layer $(b,i)$ of the deepest writer round $b$. Because layer $i$ shares the same attention projections across rounds, this same-layer alignment keeps cross-round KV representations aligned---for example, $C_1^{(r)}{\leftarrow}C_1^{(b)}$ and $C_2^{(r)}{\leftarrow}C_2^{(b)}$ when $C{=}2$. Each late step pairs this shared round-$b$ KV with a small round-local sliding window of width $w$ (Section~\ref{sec:method-execution}). The choice of writer exit round $b$ across recurrence configurations is analyzed quantitatively in Section~\ref{sec:scaling-depth}.

\paragraph{Mirrored Coda.}
In standard softmax attention layers, mirrored Coda reuses historical Prelude KV directly: each Coda layer $i{\in}\{1,\dots,D\}$ reads KV for all prior tokens $s{<}t$ from a paired Prelude layer $f(i)$ and replaces $s{=}t$ with its own uncached projection under zero cross-step window, $w_{\mathrm{coda}}{=}0$, storing no persistent KV cache while retaining all original projections; hybrid linear states and MLA latent projections are detailed in Section~\ref{sec:method-hybrid}. On symmetric three-stage backbones with $P{=}D$, we use mirrored mapping $f(i){=}P{+}1{-}i$, such as $D_1{\leftarrow}P_2, D_2{\leftarrow}P_1$ for $P{=}D{=}2$. Constructing this historical KV requires no post-exit hidden states for far-prefix tokens, enabling prefill exit at round $b$ for arbitrary $R$, while during decoding each new token still executes all Core rounds and Coda layers. Table~\ref{tab:ablation-design}b in Appendix~\ref{app:details} reports the mirrored Coda ablations.

\subsection{Shared--Local Attention and Short-Replay Execution}
\label{sec:method-execution}
\paragraph{Shared--Local Attention and Mirrored Coda.}
Without sufficient round-local context in post-exit Core rounds, generation quality degrades noticeably (Sections~\ref{sec:ablation} and~\ref{sec:scaling-context}). Following the shared--local attention formulation of LPT~\citep{lpt}, each late Core layer $(r,i)$ ($r{>}b$) concatenates shared same-layer writer KV from round $b$ with a round-local sliding window of lookback $w$, spanning $0{\le}t{-}s{\le}w$ to cover up to $w$ cached prior tokens plus the current token for $w{+}1$ local positions inside a single softmax:
\begin{equation}
\label{eq:lpt-attn}
\begin{aligned}
\tilde{K}_{t}^{(r,i)} &\!=\! \big[K_{1:t}^{(b,i)};\,K_{\max(1,t-w):t}^{(r,i)}\big], \\
\mathrm{Attn}_{t}^{(r,i)} &\!=\! \mathrm{Softmax}\!\left(\!\frac{q_t^{(r,i)}(\tilde{K}_t^{(r,i)})^{\!\top}}{\sqrt{d_h}}\!\right)\!\tilde{V}_t^{(r,i)},
\end{aligned}
\end{equation}
where $[\,\cdot\,;\,\cdot\,]$ denotes sequence-dimension concatenation and $\tilde{V}_t^{(r,i)}$ is formed identically. Unlike original LPT~\citep{lpt}---which runs full prefill without early exit and fixes shared reads to round 1---LoopExit advances shared reads to the deepest pre-exit writer round $b$. Formally, in standard softmax attention layers mirrored Coda pairs Prelude history over $1{:}t{-}1$ with its own uncached projection at $t$, balancing shallow history against the deep looped current state:
\begin{equation}
\label{eq:coda-attn}
\tilde{K}_{t}^{(\mathrm{coda},i)} = \big[K_{1:t-1}^{(\mathrm{pre},f(i))};\; k_t^{(\mathrm{coda},i)}\big],
\end{equation}
with $\tilde{V}_t^{(\mathrm{coda},i)}$ formed identically and attended via Eq.~(\ref{eq:lpt-attn}).

\paragraph{Window-Aligned Short Replay ($h{=}w$).}
Let $m{=}C(R{-}b)$ denote the number of late Core layers after exit. Matching full-length prefill outputs exactly at every decode step requires a triangular dependency suffix of length $\min(T,\, 1{+}(m{+}1{-}j)w)$ across late layers $j{=}1,\dots,m$ (Appendix Figure~\ref{fig:boundary}a), which becomes costly under large local windows. Following tail-window sliding-window attention (SWA) replay in CED architectures~\citep{deepseekv41flash}, we replay a uniform suffix of length $\min(T, h)$ across every post-exit Core layer---defaulting to \textbf{window-aligned short replay} at $h{=}w$, so prompts with $T{\le}h$ replay all $T$ tokens---while Coda executes on the final prompt position $T$ only:
\begin{equation}
\label{eq:prefill-work}
\begin{aligned}
N_{\mathrm{exact}} &= (P{+}Cb)T + D \\
&\quad + \textstyle\sum_{j=1}^{m}\min\!\big(T,\,1{+}(m{+}1{-}j)w\big), \\
N_{\mathrm{short}} &= (P{+}Cb)T + m\min(T, h) + D.
\end{aligned}
\end{equation}
Combining deepest-writer sharing, mirrored Coda, and window-aligned short replay from Eqs.~(\ref{eq:lpt-attn})--(\ref{eq:prefill-work}), LoopExit turns memory-only KV sharing into joint prefill compute and KV reduction: as prompt length $T$ grows, midpoint exit with $b{=}R/2$ and symmetric $P{=}D$ asymptotically halves both prefill compute and persistent KV cache on standard softmax backbones, as shown in Figure~\ref{fig:boundary}b and Table~\ref{tab:app-accounting} in Appendix~\ref{app:configuration}. Setting $h{=}w$ initializes decode step 1 with a complete width-$w$ local window, keeping \textbf{replay error}---the relative decode perplexity difference between short-replay and full or exact inference under identical weights---negligible. Training still runs all $R$ rounds and Coda over all tokens under causal masks aligned with Eqs.~(\ref{eq:lpt-attn})--(\ref{eq:coda-attn}). Prefill early exit and window-aligned short replay apply only at inference. During decoding, each late Core round maintains a width-$w$ local sliding-window KV cache alongside shared round-$b$ KV.

\begin{table*}[t]
\centering
\newcommand{\MainLoopExitBand}{}
\newcommand{\MainLoopExitLabel}[1]{\textbf{#1}}
\caption{Main dense pretraining results on FineWeb-Edu (2K context, $h{=}w{=}64$, two-seed means). Changes relative to the corresponding standard loop are reported in percent for perplexity and percentage points for five-task accuracy.}
\label{tab:main}
\scriptsize\setlength{\tabcolsep}{2.2pt}
\renewcommand{\arraystretch}{1.0}
\begin{tabular*}{\linewidth}{@{\extracolsep{\fill}}llrrrrrrrr@{}}
\toprule
\multirow{2}{*}{Model \& Scale} &
\multirow{2}{*}{Schedule} &
\multirow{2}{*}{\makecell[r]{Prefill\\\& KV}} &
\multirow{2}{*}{\makecell[r]{Val\\PPL $\downarrow$}} &
\multicolumn{5}{c}{Zero-Shot Accuracy (\%) $\uparrow$} &
\multirow{2}{*}{\makecell[r]{5-Task\\Avg.\ $\uparrow$}} \\
\cmidrule(lr){5-9}
 & & & & ARC-E & HellaS. & PIQA & SciQ & LAMB. & \\
\midrule
 & Standard Loop & 100\% & 19.625 & \textbf{52.80} & 33.06 & 62.79 & 78.30 & 26.17 & 50.62 \\
\MainLoopExitBand\multirow{-2}{*}{\makecell[l]{144M Loop ($R{=}8, C{=}2$)\\(20L, 11.2B)}}
 & \MainLoopExitLabel{LoopExit (Short)} & \textbf{$-$48.6\%} & \textbf{19.353 ($-$1.39\%)} & 52.13 & \textbf{33.33} & \textbf{63.25} & \textbf{79.65} & \textbf{26.78} & \textbf{51.03 ($+$0.41)} \\
 & Standard Loop & 100\% & 17.804 & \textbf{55.28} & 35.28 & \textbf{64.53} & 80.15 & 27.64 & \textbf{52.58} \\
\MainLoopExitBand\multirow{-2}{*}{\makecell[l]{262M Deep-Core ($R{=}2, C{=}8$)\\(20L, 11.2B)}}
 & \MainLoopExitLabel{LoopExit (Short)} & \textbf{$-$48.6\%} & \textbf{17.727 ($-$0.44\%)} & 53.09 & \textbf{35.49} & 64.12 & \textbf{80.20} & \textbf{28.61} & 52.30 ($-$0.27) \\
 & Standard Loop & 100\% & 14.505 & 60.84 & 43.28 & 66.35 & 84.40 & 34.63 & 57.90 \\
\MainLoopExitBand\multirow{-2}{*}{\makecell[l]{370M Loop ($R{=}8, C{=}4$)\\(40L, 29.6B)}}
 & \MainLoopExitLabel{LoopExit (Short)} & \textbf{$-$48.6\%} & \textbf{14.343 ($-$1.12\%)} & \textbf{62.14} & \textbf{43.80} & \textbf{66.87} & \textbf{84.65} & \textbf{35.83} & \textbf{58.66 ($+$0.76)} \\
 & Standard Loop & 100\% & 12.433 & \textbf{66.92} & 50.55 & 69.37 & \textbf{88.40} & 41.25 & 63.30 \\
\MainLoopExitBand\multirow{-2}{*}{\makecell[l]{770M Loop ($R{=}8, C{=}6$)\\(60L, 61.6B)}}
 & \MainLoopExitLabel{LoopExit (Short)} & \textbf{$-$48.6\%} & \textbf{12.259 ($-$1.39\%)} & 66.88 & \textbf{51.61} & \textbf{69.81} & 87.00 & \textbf{42.62} & \textbf{63.58 ($+$0.29)} \\
\bottomrule
\end{tabular*}
\end{table*}

\subsection{Extension to Hybrid Attention and MLA Backbones}
\label{sec:method-hybrid}
LoopExit's exit boundary extends directly to hybrid-attention and MLA looped architectures by adapting only each operator's cache format without backbone rewrites.

\paragraph{Hybrid Attention.}
For $k{:}1$ hybrid architectures, choosing Core block size $C$ as an integer multiple of one hybrid cycle ($k{+}1$ layers) maps each physical layer onto the same attention type across rounds, preserving the $k{:}1$ depth ratio for any $R{\ge}2$ with same-layer weight tying; cross-module Coda mirrored mapping is likewise applied within each same-type sublayer subsequence so that linear layers pair only with linear layers and softmax layers only with softmax layers. Softmax attention layers follow Section~\ref{sec:method-execution}, while constant-state linear-attention layers such as Kimi Delta Attention (KDA; \citealp{gateddeltanet,kimilinear}) exit symmetrically via boundary-state snapshotting. During training, each linear layer advances its state over the full sequence, while post-exit Core and paired Coda reader layers retain their own query $Q$ projections and reuse the keys, values, and decay gates from their paired writer-round or Prelude source layers with end-to-end gradients. At prefill, Prelude and early Core ($r{\le}b$) linear layers process the full prompt and snapshot their recurrent matrix state $S_{T-h}$ and causal \texttt{Conv1d} cache at position $T{-}h$; post-exit Core ($r{>}b$) and paired Coda linear layers skip prefix $1\dots T{-}h$ and resume from those round-$b$ and Prelude snapshots across only the trailing $h$ tokens, rather than computing only token $T$ as in softmax Coda. During decoding, each linear layer maintains its own fixed-size $O(1)$ recurrent state and causal convolution history (Alg.~\ref{alg:kda}).\looseness=-1\relax

\paragraph{Multi-Head Latent Attention (MLA).}
In MLA loops, Core weight tying directly shares the compressed latent cache $c_t^{\mathrm{KV}}$ and projections with zero extra full-length cache; for local windows in Eq.~(\ref{eq:lpt-attn}), the 69B MLA implementation uses a 512-slot ring buffer holding up to 512 local positions including the current token. For cross-module mirrored Coda, because Prelude and Coda maintain separate low-rank latent subspaces, MLA Coda independently down-projects paired Prelude hidden states into its own compact latent cache rather than sharing zero-cache KV, skipping the remaining attention and all FFN compute over prefix $1\dots T{-}h$ and executing full Coda layers only on the trailing $h$ tokens; on the 28-layer 69B MLA model, this reduces full-length latent cache banks from 28 to 20, or 28.6\%, while cutting prefill compute nearly in half.

\section{Main Results and Design Ablations}
\label{sec:results}

\subsection{Experimental Setup}
\label{sec:setup}
\paragraph{Models and Scales.}
We pretrain two looped Transformer suites from scratch. Following the Parcae setup~\citep{parcae}, our primary dense series spans 144M, 370M, and 770M eight-round loops at fixed head dimension $d_h{=}128$, complemented by a 262M two-round deep-Core model ($d{=}768$, 12 physical layers, $R{=}2, C{=}8$) covering both shallow-Core and deep-Core regimes. To test how the same exit rule transfers across attention mechanisms, we also train 51B KDA and 69B MLA looped mixture-of-experts models~\citep{bai2026loopmoe} at an 8K context length.\looseness=-1\relax

\paragraph{Baselines.}
Across dense looped scales, we compare LoopExit directly against the identical from-scratch standard looped baseline. At 144M, we further benchmark cross-round KV-sharing baselines (original LPT, \citealp{lpt}; matched-writer LPT; and CLA-2$\times$, \citealp{cla}) and pure sliding-window early exit; at 370M, we compare against budget-adapted heterogeneous looped encoder--decoder rewrites (Loop-CED, YOCO-U, and LooM), alongside depth-matched untied Transformers (418M and 1.21B) for cross-architecture contrast. Both large-scale MoEs are compared against matched-budget non-loop and standard looped baselines. Complete architectural, training, and evaluation details appear in Appendix~\ref{app:configuration}.

\paragraph{Evaluation.}
For dense models, we measure decode perplexity over 257 next-token targets starting from the final prefix position of each window in the held-out FineWeb-Edu validation split (2K context by default, up to 16K); following~\mbox{\citet{lpt}}, we report five-task zero-shot accuracy across ARC-Easy~\citep{arc}, HellaSwag~\citep{hellaswag}, PIQA~\citep{piqa}, SciQ~\citep{sciq}, and LAMBADA~\citep{lambada}. Main dense results report two-seed means (additional seeds in Appendix~\ref{app:details}), and paired perplexity differences are tested via document-level paired bootstrapping at 95\% confidence (Appendix~\ref{app:configuration}). For the 51B KDA and 69B MLA looped MoEs, we follow~\citet{bai2026loopmoe} and report MMLU~\citep{mmlu}, CMMLU~\citep{cmmlu}, C-Eval~\citep{ceval}, BBH~\citep{bbh}, and their average, plus 4K/8K exact retrieval, grounded QA, and 4K two-turn retrieval.

\subsection{Main Results: Dense and Large-Scale MoE Loops}
\label{sec:main}
\begin{table}[t]
\centering
\caption{Matched-budget four-benchmark evaluation on large-scale looped MoEs (\citealp{bai2026loopmoe}; 117.4B / 83.9B tokens) under midpoint exit ($b{=}1, w{=}512$).}
\label{tab:moe-main}
\scriptsize\setlength{\tabcolsep}{1.8pt}
\renewcommand{\arraystretch}{1.0}
\begin{tabular*}{\columnwidth}{@{\extracolsep{\fill}}lrrrrr@{}}
\toprule
 Variant (Layout) & MMLU & CMMLU & C-Eval & BBH & Avg. \\
\midrule
\multicolumn{6}{@{}l@{}}{\makebox[0pt][l]{\textbf{51B (3.24B active) KDA MoE (32L, 10B OE, 117.4B tok)}}} \\
\midrule
 Non-Loop (32L) & 56.20 & 60.31 & 58.78 & 36.41 & 52.92 \\
Standard Loop (8+8$\times$2+8) & \textbf{60.36} & \textbf{64.66} & 61.26 & 36.27 & 55.64 \\
\textbf{LoopExit (8+8$\times$2+8)} & 58.79 & 63.84 & \textbf{63.43} & \textbf{36.74} & \textbf{55.70} \\
\midrule
\multicolumn{6}{@{}l@{}}{\makebox[0pt][l]{\textbf{69B (4.37B active) MLA MoE (28L, 31B OE, 83.9B tok)}}} \\
\midrule
 Non-Loop (28L) & 47.45 & 51.15 & 49.78 & 29.70 & 44.52 \\
Standard Loop (6+8$\times$2+6) & \textbf{49.31} & \textbf{53.04} & \textbf{51.46} & 31.13 & \textbf{46.23} \\
\textbf{LoopExit (6+8$\times$2+6)} & 48.27 & 51.59 & 51.31 & \textbf{32.22} & 45.85 \\
\bottomrule
\end{tabular*}
\end{table}

\paragraph{Dense Looped Models.}
Table~\ref{tab:main} summarizes main LoopExit results on dense looped models under default midpoint exit with a local window of $w{=}64$. At 2K context, this reduces both prefill compute and persistent KV cache by 48.6\%---approaching the 50\% asymptotic limit after accounting for the 64-token replay suffix (Eq.~(\ref{eq:prefill-work}))---while preserving full $R$-round decoding. Across the 144M, 370M, and 770M eight-round models, LoopExit reduces validation perplexity by 1.1\%--1.4\% and raises mean five-task zero-shot accuracy by 0.3--0.8\,pp over the standard loop. Beyond eight-round shallow-Core models, to test the two-round deep-Core regime shared by the large-scale MoEs below, Table~\ref{tab:main} also evaluates a 262M two-round deep-Core model, where midpoint exit after a single round still lowers validation perplexity by 0.44\%, although mean five-task accuracy falls by 0.27 percentage points (Section~\ref{sec:scaling-depth}). Across all four 2K midpoint-exit configurations in Table~\ref{tab:main}, window-aligned short-replay error stays below 0.01\%.

\paragraph{Large-Scale Looped MoEs.}
Figure~\ref{fig:moe-loss} and Table~\ref{tab:moe-main} present the training loss curves and four-benchmark results for the 51B KDA (117.4B tokens) and 69B MLA (83.9B tokens) looped MoEs under midpoint exit. From 25B tokens onward across the plotted 1B-token bins, LoopExit remains well below the matched-budget non-loop baseline and slightly below the standard loop. On the four downstream benchmarks, 51B KDA LoopExit averages 55.70, improving by $+2.78$ points over the non-loop baseline and edging out the standard loop by $+0.06$ points while scoring highest on both C-Eval and BBH; 69B MLA averages 45.85, beating the non-loop baseline by $+1.33$ points, trailing the standard loop by 0.39 points on average across tasks, and surpassing it by $+1.09$ points on BBH. Section~\ref{sec:scaling-context} examines how both models fare when answers depend on evidence far back in the prompt.

\subsection{Baselines, Design Ablations, and CPT Retrofit}
\label{sec:ablation}
\begin{table}[t]
\centering
\caption{144M at 2K, two-seed means. Exact and Short share the same five-task evaluation.}
\label{tab:ablation-compare}
\scriptsize
\setlength{\tabcolsep}{1.35pt}
\begin{tabular*}{\columnwidth}{@{\extracolsep{\fill}}lrrrr@{}}
\toprule
 Method & Prefill saved & KV kept & PPL $\downarrow$ & 5-task $\uparrow$ \\
\midrule
 Standard Loop & 0.0\% & 100.0\% & 19.625 & 50.62\% \\
Orig. LPT (R1) & 0.0\% & \textbf{32.5\%} & 19.747 & 51.05\% \\
Matched-writer LPT (R4) & 0.0\% & 61.4\% & 19.464 & \textbf{51.36\%} \\
CLA-2$\times$ & 0.0\% & 60.0\% & 19.681 & 50.62\% \\
\midrule
 SWA only (no R4) & 48.6\% & 51.4\% & 19.885 & 51.05\% \\
Shared R4 only & \textbf{50.0\%} & 50.0\% & 19.655 & 50.65\% \\
LoopExit (Exact) & 43.5\% & 51.4\% & 19.354 & 51.03\% \\
\textbf{LoopExit (Short)} & 48.6\% & 51.4\% & \textbf{19.353} & 51.03\% \\
\bottomrule
\end{tabular*}
\end{table}

\paragraph{KV-Sharing Baselines and Early-Exit Ablations.}
Table~\ref{tab:ablation-compare} compares non-exiting cross-round KV-sharing baselines against early-exiting component ablations on the 144M eight-round model. LPT~\citep{lpt} and CLA~\citep{cla} reduce the KV cache but still run all eight rounds during prefill with zero prefill savings. Among the early-exit variants, removing either shared round-4 KV or the local sliding window degrades perplexity, whereas combining both yields the lowest validation perplexity. On the same LoopExit checkpoint, short replay raises 2K prefill savings from 43.5\% to 48.6\% while changing validation perplexity by less than 0.01\% relative to exact replay.\space At 144M, late Core rounds perform best with same-layer KV from the deepest writer, while for Coda at 370M the source of historical KV matters more than the precise layer pairing (Appendix~\ref{app:details}, Table~\ref{tab:ablation-design}a--b). With forward pairing, PPL falls from 14.483 for Core round 4 to 14.361 for Prelude.\looseness=-1\relax

\begin{table}[t]
\centering
\caption{370M at 2K. Both Loop-CED schedules use last-round KV sharing.}
\label{tab:ced-short}
\scriptsize
\setlength{\tabcolsep}{1.8pt}
\begin{tabular*}{\columnwidth}{@{\extracolsep{\fill}}lrrr@{}}
\toprule
Method & Prefill saved & KV kept & PPL \\
\midrule
Standard Loop & 0.0\% & 100.0\% & 14.505 \\
Loop-CED $8{\to}8$ & 13.9\% & 12.1\% & 14.589 \\
Loop-CED $4{\to}8$ & 51.1\% & 12.1\% & 14.654 \\
YOCO-U & 12.5\% & 27.5\% & 14.990 \\
LooM & 78.9\% & 10.0\% & 15.699 \\
\rowcolor{RowTint}LoopExit & 48.6\% & 51.4\% & \textbf{14.343} \\
\bottomrule
\end{tabular*}
\end{table}

\paragraph{Comparison with Heterogeneous Looped CED Rewrites.}
Table~\ref{tab:ced-short} compares LoopExit against budget-adapted Loop-CED, YOCO-U, and LooM at 370M under matched 40-layer unfolded depth and 29.6B training tokens. LoopExit and Loop-CED with four prefill rounds, eight decoding rounds, last-round KV sharing, and 128-token tail replay both cut 2K prefill compute by about half. Loop-CED retains just 12.1\% of the standard loop's KV cache, compared with 51.4\% for LoopExit. Keeping the original three-stage backbone, LoopExit achieves a validation perplexity of 14.343, below both Loop-CED at 14.654 and the standard loop at 14.505. Appendix~\ref{app:details}, Tables~\ref{tab:het-baselines-370m} and~\ref{tab:app-het-details} cover alternative schedules for the same Loop-CED checkpoint and comparisons with YOCO-U and LooM.

\paragraph{Low-Cost CPT Retrofit.}
We evaluate switching pretrained standard-loop checkpoints to LoopExit via brief continual pretraining (CPT). At 370M, adapting a standard loop to LoopExit with 2\% additional training tokens brings validation perplexity below that of the original checkpoint. Compared with continuing the standard loop on the same number of additional tokens, perplexity remains 4.3\% higher at a 10\% budget and 3.4\% higher at 20\% (Appendix~\ref{app:details}, Table~\ref{tab:cpt-retrofit}).

\section{Scaling Behavior and Mechanistic Analysis}
\label{sec:scaling}
\subsection{Core Boundaries and Long-Context Scaling}
\label{sec:scaling-depth}
\label{sec:scaling-context}
\begin{figure}[t]
  \centering
    \setkeys{Gin}{trim=0 4 0 0.7,clip}%
  \includegraphics[width=0.96\columnwidth]{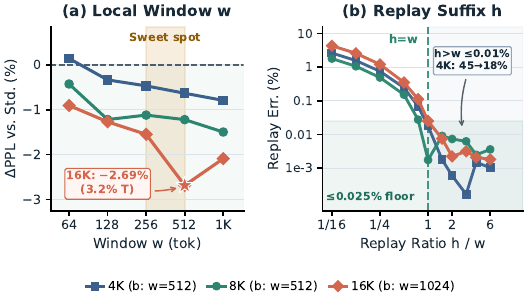}
  \caption{Long-context local window and short-replay sweeps across 4K--16K. (a) Validation perplexity change relative to the standard loop across absolute window widths $w$, with the shaded band marking the recommended 256--512 range. (b) Replay error relative to exact replay versus normalized suffix ratio $h/w$ (spanning $1/16$ to $6$), with the vertical line marking $h{=}w$.}
  \label{fig:scaling-boundaries}
\end{figure}

\paragraph{Choice of Exit Round.}
Table~\ref{tab:scaling-b-sweep} sweeps the exit round $b$ for from-scratch LoopExit models across three iso-depth 20-layer dense configurations ($8{\times}2$, $4{\times}4$, and $2{\times}8$) plus an 8-layer $2{\times}2$ shallow control. Exiting after one round lowers perplexity by 0.44\% on the two-round 262M model with eight layers per Core round, yet raises it by 1.15\% on a shallow 8-layer control. This contrast suggests that the depth accumulated before exit matters. Across the three 20-layer configurations, midpoint exit saves 48.6\% of prefill compute and serves as our default, with full sweeps in Appendix~\ref{app:longctx}, Table~\ref{tab:scaling-b-sweep}.\looseness=-1\relax

\paragraph{Long-Context Local Window Width.}
Figure~\ref{fig:scaling-boundaries}a shows validation perplexity changes relative to standard loops for 144M eight-round midpoint-exit models pretrained from scratch across window widths $w$ at 4K, 8K, and 16K contexts. Keeping the 2K width of 64 tokens slightly degrades 4K perplexity ($+0.14\%$) and narrows 8K gains noticeably, whereas widening to 256--512 tokens restores consistent improvement. The required local window therefore saturates within the 256--512-token range without needing proportional widening with context length.

\paragraph{Short-Replay Suffix Length.}
On those trained 4K, 8K, and 16K checkpoints, we sweep the inference-time short-replay suffix length $h$ from $w/16$ to $6w$ (Figure~\ref{fig:scaling-boundaries}b). Replaying less than one window increases error, whereas replaying one window keeps perplexity within about 0.025\% of exact replay; longer suffixes yield little further improvement while increasing prefill cost. Appendix~\ref{app:longctx}, Tables~\ref{tab:extensions}--\ref{tab:phase-sweep} report the full dense sweeps, and Appendix~\ref{app:details}, Table~\ref{tab:app-moe-replay} reports the corresponding MoE replay checks.

\begin{table}[t]
\centering
\caption{Mean far-prefix retrieval and QA scores (\%) at 4K and 8K. Full and Exit use the same weights.}
\label{tab:moe-retrieval}
\footnotesize
\setlength{\tabcolsep}{2.5pt}
\renewcommand{\arraystretch}{1.06}
\begin{tabular*}{\columnwidth}{@{\extracolsep{\fill}}lrrrrr@{}}
\toprule
 Model & Length & $n$ & Std. & Full & Exit \\
\midrule
\multirow{3}{*}{51B KDA} & 4K & 104 & \textbf{93.99} & \textbf{93.99} & 93.03 \\
 & 8K & 88 & \textbf{93.18} & 88.07 & 87.50 \\
 & All & 192 & \textbf{93.62} & 91.28 & 90.49 \\
\midrule
\multirow{3}{*}{69B MLA} & 4K & 104 & 91.11 & \textbf{92.79} & \textbf{92.79} \\
 & 8K & 88 & \textbf{88.86} & 87.50 & 87.50 \\
 & All & 192 & 90.08 & \textbf{90.36} & \textbf{90.36} \\
\bottomrule
\end{tabular*}
\end{table}

\paragraph{Long-Context Retrieval and Multi-Turn Evaluation.}
We test retrieval beyond the replay window (Table~\ref{tab:moe-retrieval}). With early exit, both MoEs achieve 100\% recall on 4K and 8K single-needle retrieval and 4K two-turn queries. At fixed weights, Full and Exit yield identical scores on each of the 192 far-prefix queries for 69B MLA. For 51B KDA, Exit averages 0.8 percentage points below Full. With early exit, 69B MLA scores close to its standard loop, while 51B KDA trails its standard loop by 3.1 points, mainly on multi-value retrieval and grounded QA (Appendix~\ref{app:longctx}).

\subsection{Mechanistic Analysis and Architectural Contrast}
\label{sec:mechanisms}
\label{sec:tolerance}
\paragraph{Cross-Round Key Alignment in Looped Models.}
To probe why looped models can reuse distant KV, we compare the cosine similarity of rounds 5--8 hidden states and Keys relative to round 4 in standard 144M eight-round looped models and matched 20-layer untied models (Figure~\ref{fig:mechanisms}a). Hidden states keep evolving in both architectures. Key similarity remains 0.86 at round 8 in the looped model but is near zero from round 5 onward in the untied model. Consistent with this difference, substituting round-4 distant Keys shifts attention by about 10\% in total variation in the looped model and 44\% in the untied model.\space With the same early-exit routing, validation perplexity drops more for looped than untied models at 20 layers, with similar reductions at 40 layers (Table~\ref{tab:untied-control}).

\paragraph{Cross-Round Dynamic Retrieval over Static Distant KV.}
Looped models retain multiple rounds during decoding so that successive iterations can retrieve distinct information from long contexts. On trained 144M LoopExit models, we track the attention distributions of rounds 5--8 over the shared round-4 distant KV (Figure~\ref{fig:mechanisms}b). Even though distant KV stays fixed, evolving queries shift attention to different distant positions each round. LoopExit's Top-32 Jaccard overlap relative to round 5 falls from 0.58 at round 6 to 0.28 at round 8, close to 0.29 for the standard loop with independent per-round KV.

\section{Inference Efficiency}
\label{sec:timing}
\begin{figure}[t]
  \centering
  \includegraphics[viewport=0 22 161 154,clip,width=0.78\columnwidth]{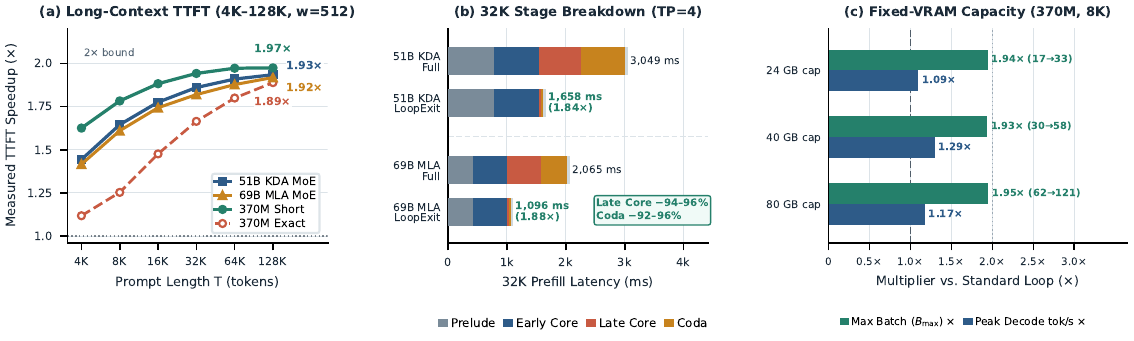}
  \caption{TTFT speedup over Standard Loop at $B{=}1$, $w{=}512$. The 69B benchmark uses controlled routing.}
  \label{fig:time-summary}
\end{figure}

To verify whether algorithmic prefill FLOP and persistent KV reductions translate into wall-clock GPU speedups and higher serving concurrency, we benchmark dense looped models (144M--770M) on a single NVIDIA H20 GPU and large-scale looped MoEs (51B KDA and 69B MLA) on 4 H20 GPUs with tensor parallelism (TP=4).

\paragraph{Prefill Speedup and Stage Breakdown.}
In single-request long-context benchmarks, LoopExit's TTFT speedup over the standard loop approaches $2\times$ as prompt length grows (Figure~\ref{fig:time-summary}). On a single GPU, window-aligned short replay scales from 1.63$\times$ at 4K to 1.97$\times$ at 128K on 370M, consistently outperforming exact replay. At 8K, 51B KDA reaches 1.65$\times$, while 69B MLA reaches 1.61$\times$ with controlled routing and 1.59$\times$ with learned routing. At 128K on system benchmarks, single-request TTFT speedups reach 1.92--1.98$\times$ across the tested dense and MoE models (Table~\ref{tab:timing}). Figure~\ref{fig:hardware}a{} compares the same weights with and without early exit at 32K, showing 92\%--96\% reductions in late Core and Coda time on both MoEs. Batched and chunked prefill timings appear in Appendix~\ref{app:hardware}.

\paragraph{Decode Latency and Memory-Bound Concurrency.}
During decoding, all $R$ rounds execute as usual to preserve full recurrent depth. At fixed batch size, both MoEs deliver decode throughput close to that of their standard loops (Table~\ref{tab:hw-70b}). At 128K with matched cache write and attention routines for single-request decoding, time per output token rises by 6.2\% on 370M and 4.8\% on 770M, whereas under near-equal KV memory the smaller cache lets 370M double concurrency and raise aggregate throughput by 1.15$\times$ (Table~\ref{tab:hw-serving}b). More importantly, under fixed memory limits, cutting persistent KV directly expands serving concurrency: at 8K context across 24--80\,GB total GPU VRAM caps, 370M increases its maximum OOM-free batch size to 1.93--1.95$\times$ and lifts peak card-level decode throughput to 1.09--1.29$\times$ (Figure~\ref{fig:hardware}b).

\section{Conclusion}
\label{sec:conclusion}
We presented \textbf{LoopExit}, a prefill early-exit method for standard Prelude--Core--Coda looped Transformers that halts prefill midway while keeping all $R$ decode rounds, cutting prefill compute nearly in half and persistent KV by up to half without architectural rewrites or adding parameters. Across 144M--770M dense models, 51B KDA and 69B MLA MoEs, and 2K--16K contexts, from-scratch LoopExit suggests three practical defaults: midpoint exit $b{=}R/2$, a bounded local window that does not grow with context length, and window-aligned replay $h{=}w$. On GPUs, these savings translate into near-$2\times$ TTFT speedups at 128K on system benchmarks and higher fixed-memory concurrency and peak throughput on 370M at 8K.

\FloatBarrier
\section*{Limitations}
This work has the following limitations that point to natural directions for future research. First, we apply a fixed midpoint exit $b{=}R/2$ uniformly to every prompt during prefill; adapting the prefill exit round dynamically to input complexity---trimming compute further on simple prefixes while preserving deeper encoding on complex ones---is an orthogonal direction. Second, LoopExit primarily reduces prefill compute and persistent KV cache while still running all $R$ rounds during decoding; further accelerating decode speed without degrading generation quality, such as through adaptive decode-time loop depth or token-level early exit, remains an open direction for future work. Third, both large-scale looped MoEs were pretrained with an 8K context window; longer-input benchmarks evaluate latency and memory scaling, while generation quality beyond 8K remains untested for these MoEs.

\FloatBarrier
{\begingroup\small\patchcmd{\thebibliography}{\setlength{\itemindent}{-\parindent}}{\setlength{\itemindent}{-\parindent}\setlength{\itemsep}{1.2pt}\setlength{\parsep}{0pt}}{}{}\patchcmd{\thebibliography}{\widowpenalty4000}{\widowpenalty10000}{}{}\bibliography{references}\endgroup}

\begin{thebibliography}{46}
\providecommand{\natexlab}[1]{#1}

\bibitem[{Ainslie et~al.(2023)Ainslie, Lee-Thorp, de~Jong, Zemlyanskiy, Lebron,
  and Sanghai}]{gqa}
Joshua Ainslie, James Lee-Thorp, Michiel de~Jong, Yury Zemlyanskiy, Federico
  Lebron, and Sumit Sanghai. 2023.
\newblock \href {https://doi.org/10.18653/v1/2023.emnlp-main.298} {{GQA}:
  Training generalized multi-query transformer models from multi-head
  checkpoints}.
\newblock In \emph{Proceedings of the 2023 Conference on Empirical Methods in
  Natural Language Processing}, pages 4895--4901, Singapore. Association for
  Computational Linguistics.

\bibitem[{Bae et~al.(2025)Bae, Kim, Bayat, Kim, Ha, Schuster, Fisch,
  Harutyunyan, Ji, Courville, and Yun}]{mor}
Sangmin Bae, Yujin Kim, Reza Bayat, Sungnyun Kim, Jiyoun Ha, Tal Schuster, Adam
  Fisch, Hrayr Harutyunyan, Ziwei Ji, Aaron Courville, and Se-Young Yun. 2025.
\newblock \href {https://arxiv.org/abs/2507.10524} {Mixture-of-recursions:
  Learning dynamic recursive depths for adaptive token-level computation}.
\newblock In \emph{Advances in Neural Information Processing Systems}.

\bibitem[{Bai et~al.(2026)Bai, Qin, Liu, Wang, Tan, Li, Zhang, Lu, Zhang,
  Zhang, Xie, and Cai}]{bai2026loopmoe}
Shipeng Bai, Jiayu Qin, Hong Liu, Xili Wang, Jianchao Tan, Jiacheng Li,
  He~Zhang, Yifan Lu, Jiaqi Zhang, Kefeng Zhang, Yuchen Xie, and Xunliang Cai.
  2026.
\newblock \href {https://arxiv.org/abs/2611.34276} {Scaling looped {MoE}
  language models under matched budgets: Information flow and parameter
  allocation}.
\newblock \emph{arXiv preprint arXiv:2611.34276}.

\bibitem[{Beltagy et~al.(2020)Beltagy, Peters, and Cohan}]{longformer}
Iz~Beltagy, Matthew~E. Peters, and Arman Cohan. 2020.
\newblock \href {https://arxiv.org/abs/2004.05150} {{Longformer}: The
  long-document transformer}.
\newblock \emph{arXiv preprint arXiv:2004.05150}.

\bibitem[{Bisk et~al.(2020)Bisk, Zellers, Le~Bras, Gao, and Choi}]{piqa}
Yonatan Bisk, Rowan Zellers, Ronan Le~Bras, Jianfeng Gao, and Yejin Choi. 2020.
\newblock \href {https://doi.org/10.1609/aaai.v34i05.6239} {{PIQA}: Reasoning
  about physical commonsense in natural language}.
\newblock In \emph{Proceedings of the {AAAI} Conference on Artificial
  Intelligence}, volume~34, pages 7432--7439.

\bibitem[{Brandon et~al.(2024)Brandon, Mishra, Nrusimha, Panda, and
  Ragan-Kelley}]{cla}
William Brandon, Mayank Mishra, Aniruddha Nrusimha, Rameswar Panda, and
  Jonathan Ragan-Kelley. 2024.
\newblock \href {https://doi.org/10.52202/079017-2758} {Reducing transformer
  key-value cache size with cross-layer attention}.
\newblock In \emph{Advances in Neural Information Processing Systems},
  volume~37, pages 86927--86957. Curran Associates, Inc.

\bibitem[{Clark et~al.(2018)Clark, Cowhey, Etzioni, Khot, Sabharwal, Schoenick,
  and Tafjord}]{arc}
Peter Clark, Isaac Cowhey, Oren Etzioni, Tushar Khot, Ashish Sabharwal, Carissa
  Schoenick, and Oyvind Tafjord. 2018.
\newblock \href {https://arxiv.org/abs/1803.05457} {Think you have solved
  question answering? {T}ry {ARC}, the {AI2} reasoning challenge}.
\newblock \emph{arXiv preprint arXiv:1803.05457}.

\bibitem[{Dao(2024)}]{flashattn2}
Tri Dao. 2024.
\newblock \href {https://openreview.net/forum?id=mZn2Xyh9Ec}
  {{FlashAttention-2}: Faster attention with better parallelism and work
  partitioning}.
\newblock In \emph{International Conference on Learning Representations}.

\bibitem[{{DeepSeek-AI}(2024)}]{deepseekv2}
{DeepSeek-AI}. 2024.
\newblock \href {https://arxiv.org/abs/2405.04434} {{DeepSeek-V2}: A strong,
  economical, and efficient mixture-of-experts language model}.
\newblock \emph{arXiv preprint arXiv:2405.04434}.

\bibitem[{{DeepSeek-AI}(2026)}]{deepseekv41flash}
{DeepSeek-AI}. 2026.
\newblock \href {https://arxiv.org/abs/2609.19969} {{DeepSeek-V4.1-Flash}:
  Pushing the limits of {KV} cache compression}.
\newblock \emph{arXiv preprint arXiv:2609.19969}.

\bibitem[{Dehghani et~al.(2019)Dehghani, Gouws, Vinyals, Uszkoreit, and
  Kaiser}]{universal_transformer}
Mostafa Dehghani, Stephan Gouws, Oriol Vinyals, Jakob Uszkoreit, and {\L}ukasz
  Kaiser. 2019.
\newblock \href {https://openreview.net/forum?id=HyzdRiR9Y7} {Universal
  transformers}.
\newblock In \emph{International Conference on Learning Representations}.

\bibitem[{Du et~al.(2026)Du, Cheng, Li, and Chen}]{loopduet}
Zhixu Du, Yuhan Cheng, Hai~(Helen) Li, and Yiran Chen. 2026.
\newblock \href {https://arxiv.org/abs/2611.07211} {Not all loops cost the
  same: Phase-dependent depth for serving looped transformers}.
\newblock \emph{arXiv preprint arXiv:2611.07211}.

\bibitem[{Geiping et~al.(2025)Geiping, McLeish, Jain, Kirchenbauer, Singh,
  Bartoldson, Kailkhura, Bhatele, and Goldstein}]{huginn}
Jonas Geiping, Sean McLeish, Neel Jain, John Kirchenbauer, Siddharth Singh,
  Brian Bartoldson, Bhavya Kailkhura, Abhinav Bhatele, and Tom Goldstein. 2025.
\newblock \href {https://doi.org/10.52202/085713-1380} {Scaling up test-time
  compute with latent reasoning: A recurrent depth approach}.
\newblock In \emph{Advances in Neural Information Processing Systems},
  volume~38, pages 41340--41391. Curran Associates, Inc.

\bibitem[{Hendrycks et~al.(2021)Hendrycks, Burns, Basart, Zou, Mazeika, Song,
  and Steinhardt}]{mmlu}
Dan Hendrycks, Collin Burns, Steven Basart, Andy Zou, Mantas Mazeika, Dawn
  Song, and Jacob Steinhardt. 2021.
\newblock \href {https://openreview.net/forum?id=d7KBjmI3GmQ} {Measuring
  massive multitask language understanding}.
\newblock In \emph{International Conference on Learning Representations}.

\bibitem[{Hsieh et~al.(2024)Hsieh, Sun, Kriman, Acharya, Rekesh, Jia, and
  Ginsburg}]{ruler}
Cheng-Ping Hsieh, Simeng Sun, Samuel Kriman, Shantanu Acharya, Dima Rekesh, Fei
  Jia, and Boris Ginsburg. 2024.
\newblock \href {https://arxiv.org/abs/2404.06654} {{RULER}: What's the real
  context size of your long-context language models?}
\newblock In \emph{Conference on Language Modeling ({COLM})}.

\bibitem[{Huang et~al.(2026)Huang, Shi, Chen, Wen, Liu, Xing, and
  Ma}]{huang2026fixedpoint}
Benhao Huang, Chufan Shi, Junlin Chen, Shicheng Wen, Zhengzhong Liu, Eric Xing,
  and Xuezhe Ma. 2026.
\newblock \href {https://arxiv.org/abs/2610.06833} {Towards looped models done
  right, part {II}: Rethinking at fixed points}.
\newblock \emph{arXiv preprint arXiv:2610.06833}.

\bibitem[{Huang et~al.(2023)Huang, Bai, Zhu, Zhang, Zhang, Su, Liu, Lv, Zhang,
  Lei, Fu, Sun, and He}]{ceval}
Yuzhen Huang, Yuzhuo Bai, Zhihao Zhu, Junlei Zhang, Jinghan Zhang, Tangjun Su,
  Junteng Liu, Chuancheng Lv, Yikai Zhang, Jiayi Lei, Yao Fu, Maosong Sun, and
  Junxian He. 2023.
\newblock \href {https://doi.org/10.52202/075280-2749} {{C-Eval}: A multi-level
  multi-discipline {C}hinese evaluation suite for foundation models}.
\newblock In \emph{Advances in Neural Information Processing Systems},
  volume~36.

\bibitem[{Jiang et~al.(2023)Jiang, Sablayrolles, Mensch, Bamford, Chaplot,
  de~las Casas, Bressand, Lengyel, Lample, Saulnier, Renard~Lavaud, Lachaux,
  Stock, Le~Scao, Lavril, Wang, Lacroix, and El~Sayed}]{mistral7b}
Albert~Q. Jiang, Alexandre Sablayrolles, Arthur Mensch, Chris Bamford,
  Devendra~Singh Chaplot, Diego de~las Casas, Florian Bressand, Gianna Lengyel,
  Guillaume Lample, Lucile Saulnier, L{\'e}lio Renard~Lavaud, Marie-Anne
  Lachaux, Pierre Stock, Teven Le~Scao, Thibaut Lavril, Thomas Wang,
  Timoth{\'e}e Lacroix, and William El~Sayed. 2023.
\newblock \href {https://arxiv.org/abs/2310.06825} {{Mistral} 7{B}}.
\newblock \emph{arXiv preprint arXiv:2310.06825}.

\bibitem[{Jordan et~al.(2024)Jordan, Jin, Boza, You, Cesista, Newhouse, and
  Bernstein}]{muon}
Keller Jordan, Yuchen Jin, Vlado Boza, Jiacheng You, Franz Cesista, Laker
  Newhouse, and Jeremy Bernstein. 2024.
\newblock \href {https://kellerjordan.github.io/posts/muon/} {{Muon}: An
  optimizer for hidden layers in neural networks}.
\newblock Technical blog post.

\bibitem[{{Kimi Team}(2025)}]{kimilinear}
{Kimi Team}. 2025.
\newblock \href {https://arxiv.org/abs/2510.26692} {{Kimi Linear}: An
  expressive, efficient attention architecture}.
\newblock \emph{arXiv preprint arXiv:2510.26692}.

\bibitem[{Kingma and Ba(2015)}]{adam}
Diederik~P. Kingma and Jimmy Ba. 2015.
\newblock \href {https://arxiv.org/abs/1412.6980} {{Adam}: A method for
  stochastic optimization}.
\newblock In \emph{International Conference on Learning Representations}.

\bibitem[{Lan et~al.(2020)Lan, Chen, Goodman, Gimpel, Sharma, and
  Soricut}]{albert}
Zhenzhong Lan, Mingda Chen, Sebastian Goodman, Kevin Gimpel, Piyush Sharma, and
  Radu Soricut. 2020.
\newblock \href {https://openreview.net/forum?id=H1eA7AEtvS} {{ALBERT}: A lite
  {BERT} for self-supervised learning of language representations}.
\newblock In \emph{International Conference on Learning Representations}.

\bibitem[{Leng et~al.(2026)Leng, Zhang, Sun, Qian, Zhao, and Zhang}]{loopced}
Jiaqi Leng, Minshen Zhang, Zhaofeng Sun, Yu-Yang Qian, Peng Zhao, and Hao
  Zhang. 2026.
\newblock \href {https://arxiv.org/abs/2611.13378} {Looping deeper without
  growing the {KV} cache: Recurrent depth for causal encoder-decoders}.
\newblock \emph{arXiv preprint arXiv:2611.13378}.

\bibitem[{Li et~al.(2024)Li, Zhang, Koto, Yang, Zhao, Gong, Duan, and
  Baldwin}]{cmmlu}
Haonan Li, Yixuan Zhang, Fajri Koto, Yifei Yang, Hai Zhao, Yeyun Gong, Nan
  Duan, and Timothy Baldwin. 2024.
\newblock \href {https://doi.org/10.18653/v1/2024.findings-acl.671} {{CMMLU}:
  Measuring massive multitask language understanding in {C}hinese}.
\newblock In \emph{Findings of the Association for Computational Linguistics:
  ACL 2024}, pages 11260--11285, Bangkok, Thailand. Association for
  Computational Linguistics.

\bibitem[{Liu et~al.(2026)Liu, Zhang, Wang, Hu, Lyu, Sun, Yang, Wang, Li, Qian,
  Si, Sun, Li, Pei, Xie, and Cai}]{liu2026oe}
Hong Liu, Jiaqi Zhang, Chao Wang, Xing Hu, Linkun Lyu, Jiaqi Sun, Xurui Yang,
  Bo~Wang, Fengcun Li, Yulei Qian, Lingtong Si, Yerui Sun, Rumei Li, Peng Pei,
  Yuchen Xie, and Xunliang Cai. 2026.
\newblock \href {https://arxiv.org/abs/2601.21204} {Scaling embeddings
  outperforms scaling experts in language models}.
\newblock \emph{arXiv preprint arXiv:2601.21204}.

\bibitem[{Loshchilov and Hutter(2019)}]{adamw}
Ilya Loshchilov and Frank Hutter. 2019.
\newblock \href {https://openreview.net/forum?id=Bkg6RiCqY7} {Decoupled weight
  decay regularization}.
\newblock In \emph{International Conference on Learning Representations}.

\bibitem[{Luo et~al.(2026)Luo, Wang, Cao, and Yan}]{kvpath}
Xuan Luo, Zhiyuan Wang, Hanzhong Cao, and Xifeng Yan. 2026.
\newblock \href {https://arxiv.org/abs/2611.16072} {{KVPath}: Connecting
  key-value representations across transformer layers}.
\newblock \emph{arXiv preprint arXiv:2611.16072}.

\bibitem[{Monea et~al.(2026)Monea, Ramji, El-Kurdi, Lastras, Artzi, Godey, and
  Fernandez~Astudillo}]{lpt}
Giovanni Monea, Keshav Ramji, Yousef El-Kurdi, Luis~A. Lastras, Yoav Artzi,
  Nathan Godey, and Ram{\'o}n Fernandez~Astudillo. 2026.
\newblock \href {https://arxiv.org/abs/2610.02383} {The surprising
  effectiveness of shared memory in looped transformers}.
\newblock \emph{arXiv preprint arXiv:2610.02383}.

\bibitem[{O'Neill and Reid(2026)}]{looplatent}
James O'Neill and Fergal Reid. 2026.
\newblock \href {https://arxiv.org/abs/2607.15456} {Looped latent attention:
  Cross-loop {KV} compression for looped transformers}.
\newblock \emph{arXiv preprint arXiv:2607.15456}.

\bibitem[{Paperno et~al.(2016)Paperno, Kruszewski, Lazaridou, Pham, Bernardi,
  Pezzelle, Baroni, Boleda, and Fern{\'a}ndez}]{lambada}
Denis Paperno, Germ{\'a}n Kruszewski, Angeliki Lazaridou, Ngoc~Quan Pham,
  Raffaella Bernardi, Sandro Pezzelle, Marco Baroni, Gemma Boleda, and Raquel
  Fern{\'a}ndez. 2016.
\newblock \href {https://doi.org/10.18653/v1/P16-1144} {The {LAMBADA} dataset:
  Word prediction requiring a broad discourse context}.
\newblock In \emph{Proceedings of the 54th Annual Meeting of the Association
  for Computational Linguistics (Volume 1: Long Papers)}, pages 1525--1534,
  Berlin, Germany. Association for Computational Linguistics.

\bibitem[{Penedo et~al.(2024)Penedo, Kydl{\'\i}{\v{c}}ek, Ben~Allal, Lozhkov,
  Mitchell, Raffel, von Werra, and Wolf}]{fineweb}
Guilherme Penedo, Hynek Kydl{\'\i}{\v{c}}ek, Loubna Ben~Allal, Anton Lozhkov,
  Margaret Mitchell, Colin Raffel, Leandro von Werra, and Thomas Wolf. 2024.
\newblock \href {https://doi.org/10.52202/079017-0970} {The {FineWeb} datasets:
  Decanting the web for the finest text data at scale}.
\newblock In \emph{Advances in Neural Information Processing Systems},
  volume~37, pages 30811--30849.

\bibitem[{Prairie et~al.(2026)Prairie, Novack, Berg-Kirkpatrick, and
  Fu}]{parcae}
Hayden Prairie, Zachary Novack, Taylor Berg-Kirkpatrick, and Daniel~Y. Fu.
  2026.
\newblock \href {https://openreview.net/forum?id=pIBqtrqFeP} {{Parcae}: Scaling
  laws for stable looped language models}.
\newblock In \emph{Conference on Language Modeling ({COLM})}.

\bibitem[{Qiao et~al.(2025)Qiao, Yao, Rajbhandari, and He}]{swiftkv}
Aurick Qiao, Zhewei Yao, Samyam Rajbhandari, and Yuxiong He. 2025.
\newblock \href {https://doi.org/10.18653/v1/2025.emnlp-main.1306} {{SwiftKV}:
  Fast prefill-optimized inference with knowledge-preserving model
  transformation}.
\newblock In \emph{Proceedings of the 2025 Conference on Empirical Methods in
  Natural Language Processing}, pages 25734--25753, Suzhou, China. Association
  for Computational Linguistics.

\bibitem[{Shazeer(2019)}]{mqa}
Noam Shazeer. 2019.
\newblock \href {https://arxiv.org/abs/1911.02150} {Fast transformer decoding:
  One write-head is all you need}.
\newblock \emph{arXiv preprint arXiv:1911.02150}.

\bibitem[{Su et~al.(2024)Su, Ahmed, Lu, Pan, Bo, and Liu}]{su2021roformer}
Jianlin Su, Murtadha Ahmed, Yu~Lu, Shengfeng Pan, Wen Bo, and Yunfeng Liu.
  2024.
\newblock \href {https://doi.org/10.1016/j.neucom.2023.127063} {{RoFormer}:
  Enhanced transformer with rotary position embedding}.
\newblock \emph{Neurocomputing}, 568:127063.

\bibitem[{Sun et~al.(2026)Sun, Dong, Ye, Huang, Wang, and Wei}]{yocou}
Yutao Sun, Li~Dong, Tianzhu Ye, Shaohan Huang, Jianyong Wang, and Furu Wei.
  2026.
\newblock \href {https://arxiv.org/abs/2604.01220} {Universal {YOCO} for
  efficient depth scaling}.
\newblock \emph{arXiv preprint arXiv:2604.01220}.

\bibitem[{Sun et~al.(2024)Sun, Dong, Zhu, Huang, Wang, Ma, Zhang, Wang, and
  Wei}]{yoco}
Yutao Sun, Li~Dong, Yi~Zhu, Shaohan Huang, Wenhui Wang, Shuming Ma, Quanlu
  Zhang, Jianyong Wang, and Furu Wei. 2024.
\newblock \href {https://doi.org/10.52202/079017-0235} {You only cache once:
  Decoder-decoder architectures for language models}.
\newblock In \emph{Advances in Neural Information Processing Systems},
  volume~37, pages 7339--7361. Curran Associates, Inc.

\bibitem[{Suzgun et~al.(2023)Suzgun, Scales, Sch{\"a}rli, Gehrmann, Tay, Chung,
  Chowdhery, Le, Chi, Zhou, and Wei}]{bbh}
Mirac Suzgun, Nathan Scales, Nathanael Sch{\"a}rli, Sebastian Gehrmann, Yi~Tay,
  Hyung~Won Chung, Aakanksha Chowdhery, Quoc~V. Le, Ed~H. Chi, Denny Zhou, and
  Jason Wei. 2023.
\newblock \href {https://doi.org/10.18653/v1/2023.findings-acl.824}
  {Challenging {BIG-Bench} tasks and whether chain-of-thought can solve them}.
\newblock In \emph{Findings of the Association for Computational Linguistics:
  ACL 2023}, pages 13003--13051, Toronto, Canada. Association for Computational
  Linguistics.

\bibitem[{Vaswani et~al.(2017)Vaswani, Shazeer, Parmar, Uszkoreit, Jones,
  Gomez, Kaiser, and Polosukhin}]{transformer}
Ashish Vaswani, Noam Shazeer, Niki Parmar, Jakob Uszkoreit, Llion Jones,
  Aidan~N. Gomez, {\L}ukasz Kaiser, and Illia Polosukhin. 2017.
\newblock \href
  {https://proceedings.neurips.cc/paper/2017/hash/3f5ee243547dee91fbd053c1c4a845aa-Abstract.html}
  {Attention is all you need}.
\newblock In \emph{Advances in Neural Information Processing Systems},
  volume~30, pages 5998--6008. Curran Associates, Inc.

\bibitem[{Welbl et~al.(2017)Welbl, Liu, and Gardner}]{sciq}
Johannes Welbl, Nelson~F. Liu, and Matt Gardner. 2017.
\newblock \href {https://doi.org/10.18653/v1/W17-4413} {Crowdsourcing multiple
  choice science questions}.
\newblock In \emph{Proceedings of the 3rd Workshop on Noisy User-generated
  Text}, pages 94--106, Copenhagen, Denmark. Association for Computational
  Linguistics.

\bibitem[{Wu and Tu(2024)}]{lckv}
Haoyi Wu and Kewei Tu. 2024.
\newblock \href {https://doi.org/10.18653/v1/2024.acl-long.602}
  {Layer-condensed {KV} cache for efficient inference of large language
  models}.
\newblock In \emph{Proceedings of the 62nd Annual Meeting of the Association
  for Computational Linguistics (Volume 1: Long Papers)}, pages 11175--11188,
  Bangkok, Thailand. Association for Computational Linguistics.

\bibitem[{Yang et~al.(2026)Yang, Diao, Yan, Chen, Wen, Gao, Zhang, Liang, Ma,
  and Xu}]{loom}
Lele Yang, Muxi Diao, Zhonghao Yan, Jiankang Chen, Bin Wen, Tingting Gao,
  Wentao Zhang, Kongming Liang, Zhanyu Ma, and Weiran Xu. 2026.
\newblock \href {https://arxiv.org/abs/2611.06835} {{LooM}: Loop-invariant
  memory for causal encoder-decoder language models}.
\newblock \emph{arXiv preprint arXiv:2611.06835}.

\bibitem[{Yang et~al.(2025)Yang, Kautz, and Hatamizadeh}]{gateddeltanet}
Songlin Yang, Jan Kautz, and Ali Hatamizadeh. 2025.
\newblock \href {https://openreview.net/forum?id=r8H7xhYPwz} {Gated delta
  networks: Improving {Mamba2} with delta rule}.
\newblock In \emph{International Conference on Learning Representations}.

\bibitem[{Zellers et~al.(2019)Zellers, Holtzman, Bisk, Farhadi, and
  Choi}]{hellaswag}
Rowan Zellers, Ari Holtzman, Yonatan Bisk, Ali Farhadi, and Yejin Choi. 2019.
\newblock \href {https://doi.org/10.18653/v1/P19-1472} {{H}ella{S}wag: Can a
  machine really finish your sentence?}
\newblock In \emph{Proceedings of the 57th Annual Meeting of the Association
  for Computational Linguistics}, pages 4791--4800, Florence, Italy.
  Association for Computational Linguistics.

\bibitem[{Zheng et~al.(2026)Zheng, Zhu, Chai, Chen, He, Xu, Hu, Zhang, Wu,
  Zhang, Luo, Li, and Cheng}]{tala}
Dehong Zheng, Tong Zhu, Yunkai Chai, Xiaoyang Chen, Zefeng He, Zhe Xu, Xuyang
  Hu, Xinyu Zhang, Zongliang Wu, Zhongzhi Zhang, Yun Luo, Yafu Li, and
  Yu~Cheng. 2026.
\newblock \href {https://arxiv.org/abs/2611.39694} {Breaking the {KV} cache
  bottleneck in looped transformers with shared token latents}.
\newblock \emph{arXiv preprint arXiv:2611.39694}.

\bibitem[{Zhu et~al.(2026)Zhu, Wang, Wang, Bai, Wang, and Bai}]{molt}
Lianghui Zhu, Shijie Wang, Xinggang Wang, Jinze Bai, Bo~Wang, and Xiang Bai.
  2026.
\newblock \href {https://arxiv.org/abs/2611.34923} {Mixture-of-loops
  transformer}.
\newblock \emph{arXiv preprint arXiv:2611.34923}.

\end{thebibliography}

\appendix
\setcounter{dbltopnumber}{3}
\renewcommand{\dbltopfraction}{0.90}
\renewcommand{\textfraction}{0.08}
\renewcommand{\dblfloatpagefraction}{0.75}
\setlength{\dblfloatsep}{4pt plus 1pt minus 1pt}\setlength{\dbltextfloatsep}{5pt plus 1pt minus 1pt}
\twocolumn[{%
\captionsetup[table]{skip=3pt}%
  \section{Model Configurations, Hyperparameters, and Compute/KV Accounting}%
\label{app:configuration}%
\par\vspace{2pt}%
\noindent\begin{minipage}{\textwidth}
\centering
\captionof{table}{Overview of model architectures and training token budgets: Panel~A summarizes dense looped, iso-depth, and untied contrast backbones on FineWeb-Edu (fixed head dimension $d_h{=}128$); Panel~B lists the two matched-budget large-scale looped MoE families (physical layers denote non-loop / looped counts).}
\label{tab:app-models}
\scriptsize\setlength{\tabcolsep}{2.2pt}
\renewcommand{\arraystretch}{0.99}
\begin{tabular*}{\linewidth}{@{\extracolsep{\fill}}lcccccc@{}}
\toprule
\multicolumn{7}{@{}l@{}}{\makebox[0pt][l]{\textbf{A. Dense Looped, Iso-Depth, and Untied Contrast Models (FineWeb-Edu, Fixed $d_h{=}128$)}}} \\
\midrule
 Model &
Layout ($P{+}C{\times}R{+}D$) &
Phys. &
Unfolded $L$ &
$d$ / Heads / FFN&
Total / Non-Emb &
Tokens \\
\midrule
144M Loop & $2{+}2{\times}8{+}2$ & 6 & 20 & 768 / 6 / 3,072 & 144.3M / 43.7M & 11.2B \\
184M Iso-Depth ($R{=}4$) & $2{+}4{\times}4{+}2$ & 8 & 20 & 768 / 6 / 3,072 & 183.6M / 57.8M & 11.2B \\
144M Shallow ($R{=}2$) & $2{+}2{\times}2{+}2$ & 6 & 8 & 768 / 6 / 3,072 & 144.3M / 43.7M & 11.2B \\
262M Deep-Core ($R{=}2$) & $2{+}8{\times}2{+}2$ & 12 & 20 & 768 / 6 / 3,072 & 262.3M / 86.1M & 11.2B \\
370M Loop & $4{+}4{\times}8{+}4$ & 12 & 40 & 1,024 / 8 / 4,096 & 388.0M / 153.1M & 29.6B \\
770M Loop & $6{+}6{\times}8{+}6$ & 18 & 60 & 1,280 / 10 / 5,120 & 776.7M / 357.2M & 61.6B \\
418M Untied & Untied & 20 & 20 & 768 / 6 / 3,072 & 418.4M & 11.2B \\
1.21B Untied & Untied & 40 & 40 & 1,024 / 8 / 4,096 & 1.21B & 29.6B \\
\addlinespace[2pt]
\midrule
\multicolumn{7}{@{}l@{}}{\makebox[0pt][l]{\textbf{B. Large-Scale Looped MoE Families (Matched Total Budget)}}} \\
\midrule
 Model Family &
Active / Total (OE) &
Phys. &
Unfolded $L$ &
Layouts (Non-Loop / Loop \& LoopExit) &
Tokens &
LoopExit ($b, w$) \\
\midrule
51B KDA MoE & 3.24B / 51B (10B OE) & 32 / 24 & 32 & 32L / $8{+}8{\times}2{+}8$ & 117.44B & $b{=}1, w{=}512$ \\
69B MLA MoE & 4.37B / 69B (31B OE) & 28 / 20 & 28 & 28L / $6{+}8{\times}2{+}6$ & 83.89B & $b{=}1, w{=}512$ \\
\bottomrule
\end{tabular*}
\end{minipage}
\par\vspace{4pt}%
\noindent\begin{minipage}{\textwidth}
\centering
\captionof{table}{Training hyperparameter summary for the dense looped suite (Parcae) and large-scale looped MoEs.}
\label{tab:app-hparams}
\scriptsize\setlength{\tabcolsep}{3.0pt}
\renewcommand{\arraystretch}{1.00}
\begin{tabular*}{\linewidth}{@{\extracolsep{\fill}}lll@{}}
\toprule
 Hyperparameter / Setting &
Dense Looped Suite (Parcae) &
Large-Scale Looped MoEs (\citealp{bai2026loopmoe}) \\
\midrule
 Dataset \& Tokenizer & FineWeb-Edu, 32K BPE (\texttt{parcae-tokenizer}) & Setup of~\citet{bai2026loopmoe} \\
Context Length & 2,048 (4K--16K for context scaling) & 8,192 \\
Precision & BF16 & BF16 \\
Optimizer & Adam ($\beta_1{=}0.9, \beta_2{=}0.95, \epsilon{=}10^{-8}$) & Muon + AdamW ($\beta_1{=}0.9, \beta_2{=}0.95$) \\
LR \& Schedule & $6{\times}10^{-4}{\to}6{\times}10^{-5}$ WSD, 95-step warmup & $7.5{\times}10^{-4}$ linear warmup $\to$ constant \\
Global Batch Size & 256 seqs & $1{,}024{\to}4{,}096{\to}8{,}192$ seqs \\
Weight Decay / Grad Clip & 0.1 / 1.0 & 0.1 (0 on gates) / 1.0 \\
Attention / Hidden Dropout & 0 / 0 & 0 / 0 \\
\bottomrule
\end{tabular*}
\end{minipage}
\par\vspace{4pt}%
}]
\begin{figure*}[t]
  \centering
  \includegraphics[width=1.0\linewidth]{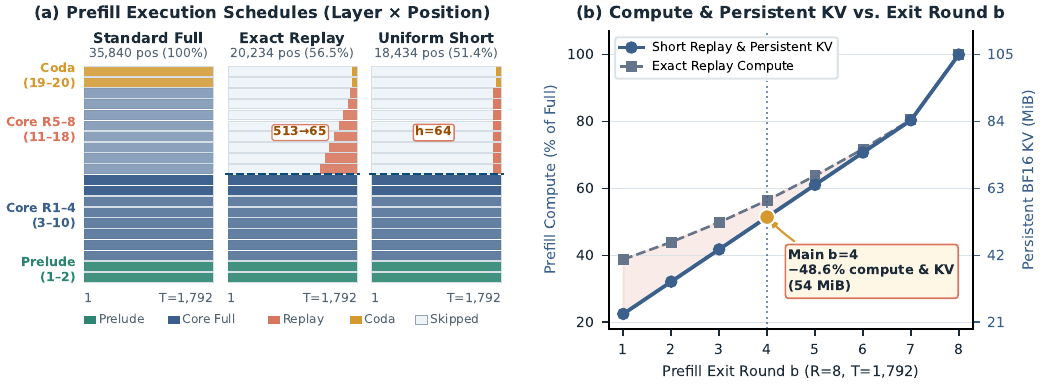}
  \caption{Prefill execution schedules and compute/cache scaling across exit rounds $b$. (a) Layer-by-position coverage on an eight-round loop at $T{=}1{,}792$ under full-length prefill, dependency-exact triangular replay, and uniform short replay ($h{=}w{=}64$). (b) Normalized prefill compute (left axis) and persistent BF16 KV cache (right axis) versus $b$, with shading showing exact-replay cascade overhead over short replay.}
  \label{fig:boundary}
\end{figure*}

\begin{table*}[t]
\centering
\caption{Exact prefill layer-position and persistent BF16 KV accounting across model scales and contexts (accompanying Figure~\ref{fig:boundary}; dense per-token-layer unit $a{=}2 H_{\mathrm{kv}} d_h \cdot 2\,\mathrm{B}$).}
\label{tab:app-accounting}
\scriptsize\setlength{\tabcolsep}{1.8pt}
\renewcommand{\arraystretch}{0.98}
\begin{tabular*}{\linewidth}{@{\extracolsep{\fill}}lcrrrrr@{}}
\toprule
 Model \& Config &
\makecell[c]{Prompt $T$ /\\Replay $h$}&
\makecell[r]{Standard\\Layer-Pos}&
\makecell[r]{Short Layer-Pos\\(Save)}&
\makecell[r]{Unit\\$a$}&
\makecell[r]{Std.\ KV\\(MiB)}&
\makecell[r]{LoopExit KV\\(MiB, Save)}\\
\midrule
144M Loop ($R{=}8, C{=}2$, 20L) & 1,792 / 64 & 35,840 & 18,434 ($-$48.57\%) & 3,072\,B & 105.00 & 54.00 ($-$48.57\%) \\
262M Deep-Core ($R{=}2, C{=}8$, 20L) & 1,792 / 64 & 35,840 & 18,434 ($-$48.57\%) & 3,072\,B & 105.00 & 54.00 ($-$48.57\%) \\
370M Loop ($R{=}8, C{=}4$, 40L) & 1,792 / 64 & 71,680 & 36,868 ($-$48.57\%) & 4,096\,B & 280.00 & 144.00 ($-$48.57\%) \\
770M Loop ($R{=}8, C{=}6$, 60L) & 1,792 / 64 & 107,520 & 55,302 ($-$48.57\%) & 5,120\,B & 525.00 & 270.00 ($-$48.57\%) \\
\addlinespace[2pt]
144M Long-Context 4K (20L) & 3,840 / 512 & 76,800 & 42,498 ($-$44.66\%) & 3,072\,B & 225.00 & 124.50 ($-$44.67\%) \\
144M Long-Context 8K (20L) & 7,936 / 512 & 158,720 & 83,458 ($-$47.42\%) & 3,072\,B & 465.00 & 244.50 ($-$47.42\%) \\
144M Long-Context 16K (20L) & 16,128 / 512 & 322,560 & 165,378 ($-$48.73\%) & 3,072\,B & 945.00 & 484.50 ($-$48.73\%) \\
\midrule
51B KDA MoE ($8{+}8{\times}2{+}8$, 32L) & 131,072 / 512 & 4,194,304 & 2,105,344 ($-$49.80\%) & \multicolumn{3}{r}{Softmax full KV $-$50.0\%; linear $O(1)$ state} \\
69B MLA MoE ($6{+}8{\times}2{+}6$, 28L) & 131,072 / 512 & 3,670,016 & 1,842,176 ($-$49.80\%$^*$) & \multicolumn{3}{r}{Full latent KV banks $28{\to}20$ ($-$28.6\%, $+$40.0\% cap.)} \\
\bottomrule
\end{tabular*}
\par\vspace{1pt}\noindent\parbox{\linewidth}{\scriptsize Both 128K MoE layer-position counts include replay of the last $h{=}512$ tokens in the late Core and Coda layers (Section~\ref{sec:method-hybrid}). $^*$69B MLA savings exclude the Prelude$\to$Coda low-rank KV down-projection.}
\end{table*}

\paragraph{Model Configurations and Training Recipes.}
Tables~\ref{tab:app-models} and~\ref{tab:app-hparams} summarize all model architectures, token budgets, and training hyperparameters. All dense looped backbones follow the three-stage Parcae design~\citep{parcae} with RoPE~\citep{su2021roformer} and fixed head dimension $d_h{=}128$ (144M--770M include alternating value-embedding tables; total and non-embedding parameter counts appear in Table~\ref{tab:app-models}). All dense looped models are pretrained from scratch in BF16 on shuffled FineWeb-Edu~\citep{fineweb} using Adam~\citep{adam}, allocating ${\sim}80\times$ tokens per parameter across our primary series ($11.2\mathrm{B}$, $29.6\mathrm{B}$, and $61.6\mathrm{B}$ tokens for 144M, 370M, and 770M, respectively). Both large-scale looped MoE families~\citep{bai2026loopmoe} train with Muon~\citep{muon} and AdamW~\citep{adamw}, using gated recurrent state updates, Prelude-to-Coda skip connections, over-embedding (OE)~\citep{liu2026oe}, and uniform expert-pool expansion under matched total parameter budgets.

\paragraph{Evaluation Protocol and Statistical Testing.}
Each dense validation sample takes $L{+}1$ consecutive FineWeb-Edu tokens whose first $L$ tokens serve as model input, split into $L{-}256$ prefix inputs---$1{,}792$, $3{,}840$, $7{,}936$, and $16{,}128$ tokens at 2K, 4K, 8K, and 16K---and 256 continuation inputs, scoring 257 next-token prediction targets from the final prefix position through the final input position. All validation shards are strictly disjoint from the training stream, with Primary Val comprising 1,024, 1,214, 386, and 300 windows at 2K, 4K, 8K, and 16K, totaling 263,168 targets per model at 2K.

We evaluate dense decode perplexity in two stages. The prefix uses window-aligned short replay at $h{=}w$, followed by full $R$-round teacher-forced decoding on the 256 continuation inputs. Dense five-task zero-shot evaluation scores candidate continuations under the trained LoopExit attention topology, where prompts with $T{\le}w$ stay within the local window and prompts with $T{>}w$ access distant prefix tokens via shared round-$b$ and Prelude KV.
\begin{table}[tb]
\centering
\caption{Five-task accuracy on prompts longer than 64 tokens. Of 20,409 prompts, 7,785 exceed 64 tokens (38.14\%) and 286 exceed 128 (1.40\%). We micro-average over the 7,785 prompts and then average over two seeds. Table~\ref{tab:main} uses a macro-average over tasks.}
\label{tab:prompt-subset}
\small
\begin{tabular*}{\columnwidth}{@{\extracolsep{\fill}}lrrr@{}}
\toprule
 Model & Standard & Full & Exit\\
\midrule
144M & 30.90\% & 31.36\% & 31.16\%\\
370M & 40.05\% & 41.12\% & 40.87\%\\
\bottomrule
\end{tabular*}
\end{table}

On MMLU, CMMLU, C-Eval, and BBH (Table~\ref{tab:moe-main}), the shared evaluation harness scores trained LoopExit MoEs with midpoint exit at $b{=}1, w{=}512$. The aggregate scores do not give the fraction of prompts longer than 512 tokens. All MoE replay and far-prefix retrieval prompts exceed this length.

For paired comparisons with document-level negative log-likelihoods---Table~\ref{tab:main} as well as paired early-exit comparisons in Appendices~\ref{app:details}--\ref{app:longctx}---we estimate 95\% confidence intervals using 10,000 paired bootstrap resamples of documents. Training-seed variability is reported separately in Appendix~\ref{app:details}.

\paragraph{370M Heterogeneous Looped CED Baseline Specifications.}
All three heterogeneous baselines in Appendix~\ref{app:details}, Table~\ref{tab:het-baselines-370m} share the exact vocabulary, optimizer schedule, six alternating value embeddings, and 29.6B-token data stream of Parcae-370M, aligned to 40 unfolded layers and 377.5M--392.2M total parameters (388.0M for Standard Loop and LoopExit) in budget-adapted configurations. Loop-CED~\citep{loopced} combines 2 Prelude layers, a 4-layer Core looped 8 rounds (34 encoder layers), and a 6-layer non-recurrent decoder with RoPE throughout. The first Core layer per round and the first decoder layer write dedicated global KV, paired with $w{=}128$ and Poisson random training depth. For each seed, we use the same checkpoint for $8{\to}8$ per-round caching, $8{\to}8$ last-round sharing, and $4{\to}8$ last-round sharing. The last schedule skips rounds 5--8 and all six decoder layers on the distant prefix and replays the last $h{=}128$ tokens.

YOCO-U~\citep{yocou} follows a decoder--decoder architecture adapted to our 40-layer matched-parameter budget by looping a 7-layer sliding-window self-decoder for 5 rounds (35 SWA layers, $w{=}512$, adapting YOCO-U's symmetric $L/2{+}L/2$, $T{=}3$ default), projecting a single boundary global KV with NoPE into 5 cross-decoder layers and skipping those 5 layers during prefill.

\Needspace{9\baselineskip}
LooM~\citep{loom} originally used ${\sim}204\mathrm{M}$ parameters with a 6-layer encoder and 3--21 unfolded decoder layers trained on 5B tokens. To match our 40-layer, 388M-parameter, 29.6B-token budget, we retain its single-pass 6-layer encoder ($w{=}256$, two encoder global KVs plus one fixed boundary global KV), 6 physical decoder layers ($w{=}128$), and Publish-Once mechanism under the shared training schedule, extending sequential decoder unrolling to 34 unfolded layers and skipping all 34 decoder layers during prefill. The three -Ctrl variants in Appendix~\ref{app:details}, Table~\ref{tab:app-het-details} further standardize each baseline to a $w{=}64$ local window, full-stack RoPE, and fixed unfolded depth (with Loop-CED-Ctrl also sharing its global KV projection to match 388.0M parameters) while keeping the same layer allocations.

\paragraph{Exact Layer-Position and Persistent KV Accounting.}
Figure~\ref{fig:boundary} and Table~\ref{tab:app-accounting} report exact prefill layer-position compute and persistent BF16 KV cache footprints across model scales and contexts ($T{=}1{,}792{=}2{,}048{-}256$ at 2K), where 144M ($R{=}8, C{=}2, b{=}4$) and 262M deep-Core ($R{=}2, C{=}8, b{=}1$) share the exact same distribution of 10 full-prefix layers, 8 late Core layers, and 2 Coda layers. By contrast, dependency-exact replay at 2K must evaluate suffixes $(513, 449, \dots, 65)$ across the 8 late Core layers (summing to $2{,}312$), reducing prefill savings to $43.54\%$ ($20{,}234$ layer-positions), and degrades further to $26.32\%$--$26.93\%$ at 4K/8K ($w/T{=}12.9\%\text{--}13.3\%$).

\newpage
\newcounter{kdaprocedure}
\par\medskip\noindent
\begin{minipage}{\columnwidth}
\normalsize
\hrule\smallskip
\refstepcounter{kdaprocedure}\label{alg:kda}%
\textbf{Algorithm~\thekdaprocedure\quad KDA state updates}\par
\smallskip\hrule\smallskip
 For a $k{:}1$ hybrid with $(k+1)\mid C$, let $c=\max(0,T-h)$. For reader $j$, let $s(j)$ be the same Core layer in round $b$ or its paired Prelude layer. Let $S$ denote the recurrent matrix and $H$ the last $d-1$ inputs of a width-$d$ causal convolution.
\begin{enumerate}[leftmargin=1.5em,label=\arabic*.,nosep]
\item \mbox{}\textbf{Training.} Run each layer over the sequence. Each reader uses its own $Q$ and its source's $K,V$ and decay gates. Advance each state separately and backpropagate through the source.
\item \textbf{Prefill.} Run Prelude and Core rounds $1$ to $b$ over the prompt. Save each source's $(S_c,H_c)$ at the cut, using the initial state if $c=0$. Retain the suffix keys, values and decay gates.
\item For each later Core or Coda reader $j$, set\\
\hspace*{0.4em}$(S^j,H^j)\gets\operatorname{copy}(S_c^{s(j)},H_c^{s(j)})$.
\item \textbf{Replay.} At $c+1,\ldots,T$, use the reader's $Q$ and the saved source projections. Update only $S^j,H^j$ and leave the snapshot intact.
\item \textbf{Decode.} Run all $R$ rounds per token. Starting at the prompt boundary, advance each layer's own state and convolution history token by token without a full-length KV cache.
\end{enumerate}
\smallskip\hrule
\end{minipage}
\par\medskip

\FloatBarrier

\twocolumn[{%
\captionsetup[table]{skip=4pt}%
\section{MoE Loss Curves, Heterogeneous Baselines, Design Ablations, CPT Retrofit, and MoE Short Replay}%
\label{app:details}%
\par\vspace{4pt}%
\begingroup
\centering
\captionof{table}{Heterogeneous looped encoder--decoder baselines at the 370M scale, with 40 unfolded layers and 29.6B training tokens. We report two-seed means on the 2K validation set and native five-task scores. $\Delta$ is relative to Standard Loop. $T_p{\to}T_d$ gives the far-prefix prefill and decode rounds. Both last-round Loop-CED schedules use the same checkpoint. Paired scores by schedule appear below.}
\label{tab:het-baselines-370m}
\fontsize{6.6}{7.4}\selectfont\setlength{\tabcolsep}{2.6pt}
\renewcommand{\arraystretch}{0.91}
\begin{tabular*}{\linewidth}{@{\extracolsep{\fill}}lrrrrrr@{}}
\toprule
 Method &
Params &
Global KV &
Total KV (2K) &
Prefill Save &
Val PPL (vs.\ Std.) $\downarrow$ &
5-Task Avg.\ $\uparrow$ \\
\midrule
 Standard Loop & 388.0M & 100.0\% (40/40) & 100.0\% & 0.0\% & 14.505 (---) & 57.90\% \\
Loop-CED ($8{\to}8$, per-round, $w{=}128$)~\citep{loopced} & 392.2M & 22.5\% (9/40) & 29.6\% & $-$13.9\% & 14.593 ($+$0.61\%) & 57.38\% \\
Loop-CED ($8{\to}8$, last-round, $w{=}128$) & 392.2M & 5.0\% (2/40) & 12.1\% & $-$13.9\% & 14.589 ($+$0.58\%) & --- \\
Loop-CED ($4{\to}8$, last-round, $w{=}128$) & 392.2M & 5.0\% (2/40) & 12.1\% & $-$51.1\% & 14.654 ($+$1.03\%) & --- \\
YOCO-U ($w{=}512$, NoPE)~\citep{yocou} & 377.5M & \textbf{2.5\% (1/40)} & 27.5\% & $-$12.5\% & 14.990 ($+$3.35\%) & 57.75\% \\
LooM ($w{=}256/128$, rand-depth)~\citep{loom} & 388.0M & 7.5\% (3/40) & \textbf{10.0\%} & \textbf{$-$78.9\%} & 15.699 ($+$8.23\%) & 56.02\% \\
\rowcolor{RowTint}\textbf{LoopExit ($b{=}4, w{=}64, w_{\mathrm{coda}}{=}0$)} & 388.0M & 50.0\% (20/40) & 51.4\% & $-$48.6\% & \textbf{14.343 ($-$1.12\%)} & \textbf{58.66\%} \\
\bottomrule
\end{tabular*}
\endgroup
\par\medskip
\noindent\begin{minipage}{\textwidth}
\centering
\captionof{table}{Complete eight-way two-seed per-task zero-shot breakdowns for the 370M heterogeneous looped CED comparison (2K Primary Val and five zero-shot tasks, two-seed means), covering all five budget-adapted arms in Table~\ref{tab:het-baselines-370m} plus three controlled variants (-Ctrl: $w{=}64$, fixed depth, RoPE); best values per column are bolded.}
\label{tab:app-het-details}
\fontsize{6.6}{7.4}\selectfont\setlength{\tabcolsep}{2.4pt}\renewcommand{\arraystretch}{0.93}
\begin{tabular*}{\linewidth}{@{\extracolsep{\fill}}lrrrrrrrr@{}}
\toprule
 Method &
Val PPL $\downarrow$ &
vs.\ Std. &
ARC-E &
HellaSwag &
PIQA &
SciQ &
LAMBADA &
5-Task Avg.\ $\uparrow$ \\
\midrule
 Standard Loop & 14.505 & --- & 60.84 & 43.28 & 66.35 & 84.40 & 34.63 & 57.90\% \\
Loop-CED ($8{\to}8$, per-round) & 14.593 & $+$0.61\% & 60.59 & 42.38 & 66.95 & 83.95 & 33.05 & 57.38\% \\
YOCO-U~\citep{yocou} & 14.990 & $+$3.35\% & 61.55 & 42.23 & 66.68 & 84.55 & 33.74 & 57.75\% \\
LooM~\citep{loom} & 15.699 & $+$8.23\% & 59.41 & 39.63 & 66.43 & 82.90 & 31.75 & 56.02\% \\
\cmidrule(lr){1-9}
Loop-CED-Ctrl ($w{=}64$) & 14.543 & $+$0.27\% & 61.93 & 43.10 & 66.65 & 82.75 & 33.76 & 57.64\% \\
YOCO-U-Ctrl ($w{=}64$) & 15.378 & $+$6.02\% & 61.03 & 41.72 & 66.57 & 81.80 & 34.37 & 57.10\% \\
LooM-Ctrl ($w{=}64$) & 15.539 & $+$7.13\% & 58.44 & 39.64 & \textbf{67.06} & 83.00 & 30.77 & 55.78\% \\
\midrule
\rowcolor{RowTint}\textbf{LoopExit ($b{=}4, w{=}64$)} & \textbf{14.343} & \textbf{$-$1.12\%} & \textbf{62.14} & \textbf{43.80} & 66.87 & \textbf{84.65} & \textbf{35.83} & \textbf{58.66\%} \\
\bottomrule
\end{tabular*}
\end{minipage}
\par\smallskip
}]
\begin{figure}[t]
  \centering
  \includegraphics[width=\columnwidth]{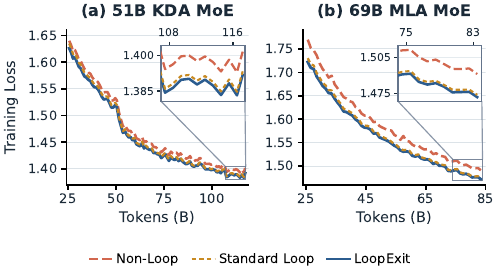}
  \caption{Training loss curves of the 51B KDA and 69B MLA looped MoEs. From 25B tokens onward across the plotted 1B-token bins, LoopExit stays well below the matched-budget non-loop baseline and slightly below the standard loop.}
  \label{fig:moe-loss}
\end{figure}

\begin{table*}[t]
\centering
\caption{Long-prompt short-replay fidelity at $T{>}h{=}512$ on four GPUs with TP=4. Perplexity and per-token $|\Delta\log p|$ use fixed continuations from 64 held-out documents. First-token agreement uses separate greedy runs on 64 examples for 51B and 16 for 69B at each length. TTFT speedup is relative to same-weight Full.}
\label{tab:app-moe-replay}
\fontsize{6.6}{7.4}\selectfont\setlength{\tabcolsep}{2.8pt}\renewcommand{\arraystretch}{0.94}
\begin{tabular*}{\linewidth}{@{\extracolsep{\fill}}lrrrrr@{}}
\toprule
 Model \& Regime &
Skipped Prefix &
$\Delta$PPL (vs.\ Full) &
Per-Tok $|\Delta\log p|$ (Mean / p95) &
Tok-1 Match &
TTFT Speedup \\
\midrule
69B MLA (2K, $T{=}1{,}792$) & 1,280 & $+$0.081\% & 0.0169 / 0.0650 & 16/16 (100\%) & --- \\
69B MLA (4K, $T{=}3{,}840$) & 3,328 & $+$0.024\% & 0.0170 / 0.0644 & 16/16 (100\%) & --- \\
\midrule
51B KDA (2K, $T{=}1{,}792$) & 1,280 & $+$0.001\% & 0.0045 / 0.0304 & 62/64 (96.9\%) & 1.11$\times$ \\
51B KDA (4K, $T{=}3{,}840$) & 3,328 & $+$0.033\% & 0.0158 / 0.0622 & 64/64 (100\%) & 1.40$\times$ \\
\bottomrule
\end{tabular*}
\end{table*}

\begin{figure*}[t]
  \centering
  \includegraphics[width=0.88\linewidth]{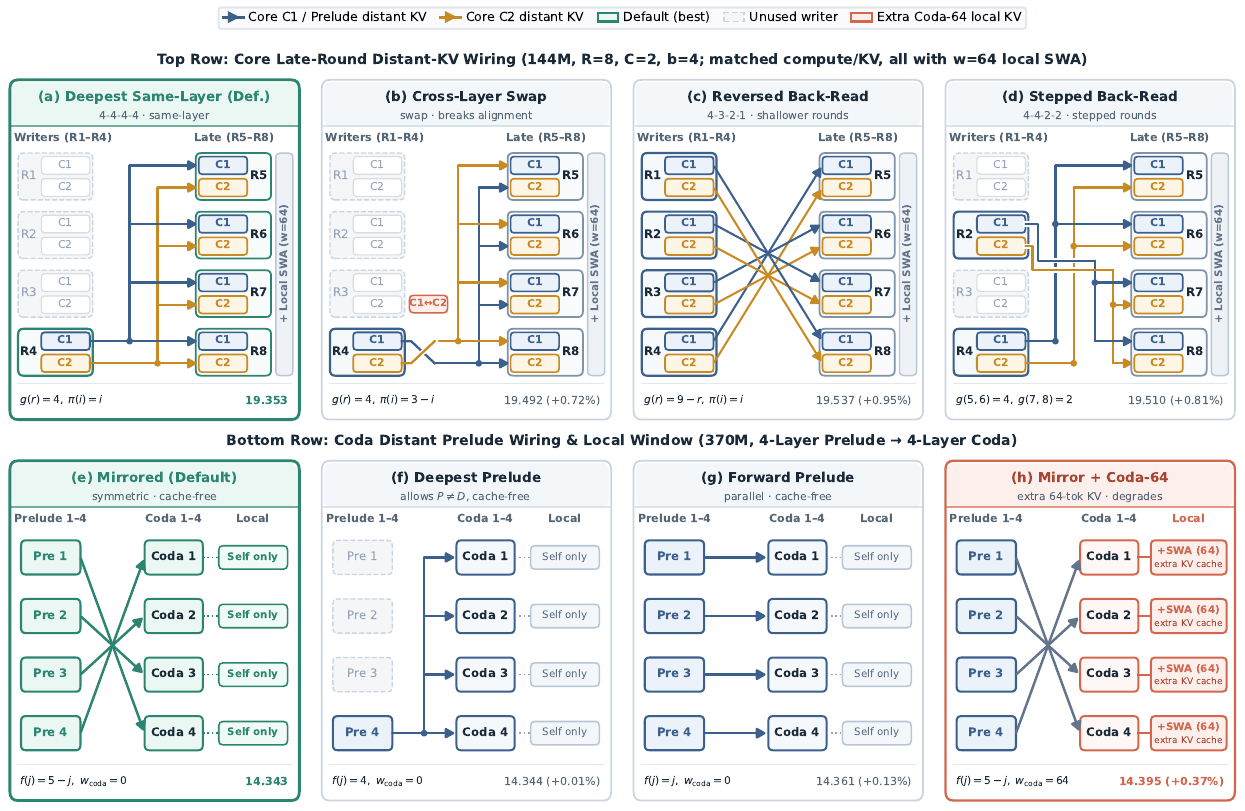}
  \caption{Topology schematics for representative Core and Coda sharing ablations in Table~\ref{tab:ablation-design}. Top row (a)--(d): matched-compute, matched-KV late-Core distant-KV wiring on the 144M eight-round model ($R{=}8, C{=}2, b{=}4$, all using $w{=}64$ local SWA): default deepest same-layer (a) connects late $C_1/C_2$ to round $R_4$; (b) swaps $C_1{\leftrightarrow}C_2$; (c)--(d) back-read shallower writer rounds. Bottom row (e)--(h): Coda wiring on the 370M model ($P{=}D{=}4$): (e)--(g) compute only the current token ($w_{\mathrm{coda}}{=}0$, with deepest-Prelude (f) directly supporting $P{\neq}D$); (h) adds a 64-token local sliding-window cache ($w_{\mathrm{coda}}{=}64$).}
  \label{fig:app-wiring}
\end{figure*}

\begin{table}[t]
\centering
\caption{Core and Coda sharing ablations and factorial/sequential ablation matching the two design rules in Section~\ref{sec:method-routing} (Primary Val, two-seed means; $\leftarrow$ denotes distant-KV source; $\Delta$ is vs.\ each group's tinted default in (a)--(b) and vs.\ each scale's Standard Loop in (c)).}
\label{tab:ablation-design}
\fontsize{6.3}{7.25}\selectfont\setlength{\tabcolsep}{1.6pt}
\renewcommand{\arraystretch}{1.03}
\begin{tabularx}{\columnwidth}{l>{\raggedright\arraybackslash}Xrr}
\toprule
 Variant &
Wiring Rule &
\makecell[r]{Val\\PPL $\downarrow$}&
$\Delta$ \\
\midrule
\multicolumn{4}{l}{\textbf{(a) Core Distant-KV Wiring (144M, with $w{=}64$ local SWA)}} \\
\midrule
\rowcolor{RowTint}
\textbf{Deepest (Def., 4-4-4-4)} & \textbf{R5--8 $\leftarrow$ R4 (same)} & \textbf{19.353} & \textbf{0.00\%} \\
Cross-Layer (swap) & R5--8 $\leftarrow$ R4 ($C_1{\leftrightarrow}C_2$) & 19.492 & $+$0.72\% \\
Stepped (4-4-2-2) & R5,6$\leftarrow$R4;\,R7,8$\leftarrow$R2 & 19.510 & $+$0.81\% \\
Reversed (4-3-2-1) & R5--8 $\leftarrow$ R4--1 (same)& 19.537 & $+$0.95\% \\
\midrule
\multicolumn{4}{l}{\textbf{(b) Coda Distant-KV Wiring (370M, +curr.-token proj.) \& Local Scope}} \\
\midrule
\rowcolor{RowTint}
\textbf{Mirrored (Def.)} & \textbf{Coda 1--4 $\leftarrow$ Pre 4--1} & \textbf{14.343} & \textbf{0.00\%} \\
Deepest Prelude & Coda 1--4 $\leftarrow$ Pre 4 & 14.344 & $+$0.01\% \\
Forward Prelude & Coda 1--4 $\leftarrow$ Pre 1--4 & 14.361 & $+$0.13\% \\
Core4 Deepest & Coda 1--4 $\leftarrow$ Core 4.4 & 14.468 & $+$0.87\% \\
Core4 Forward & Coda 1--4 $\leftarrow$ Core 4.1--4.4 & 14.483 & $+$0.98\% \\
\cmidrule(lr){1-4}
\textit{Mirrored (Def., repeated)} & \textit{Pre 4--1, +curr.-token proj.} & \textit{14.343} & \textit{0.00\%} \\
Mirror (Prelude only) & Pre 4--1, Prelude KV only & 14.474 & $+$0.92\% \\
Mirror + Coda-64 & Pre 4--1, +SWA 64 & 14.395 & $+$0.37\% \\
Standard Loop (Ref.) & Independent full KV & 14.505 & $+$1.13\% \\
\midrule
\multicolumn{4}{l}{\textbf{(c) Factorial \& Sequential Ablation ($\Delta$ vs.\ Standard Loop)}} \\
\midrule
144M Standard Loop & Full Core + indep.\ Coda & 19.625 & --- \\
144M + Mirrored Coda & Full Core + mirrored Coda & 19.454 & $-$0.88\% \\
144M + Shared Core (LPT-R4) & Shared Core KV ($b{=}4$) + indep.\ Coda & 19.464 & $-$0.82\% \\
\rowcolor{RowTint}
\textbf{144M LoopExit} & \textbf{Shared Core KV ($b{=}4$) + mirrored Coda} & \textbf{19.353} & \textbf{$-$1.39\%} \\
\cmidrule(lr){1-4}
370M Standard Loop & Full Core + indep.\ Coda & 14.505 & --- \\
370M + Mirrored Coda & Full Core + mirrored Coda & 14.488 & $-$0.11\% \\
\rowcolor{RowTint}
\textbf{370M LoopExit} & \textbf{Shared Core KV ($b{=}4$) + mirrored Coda} & \textbf{14.343} & \textbf{$-$1.12\%} \\
\bottomrule
\end{tabularx}
\par\vspace{2pt}\noindent\parbox{\columnwidth}{\fontsize{6.1}{7.1}\selectfont Note: In (c), LPT-R4 includes the local window and joint rows use Short replay. Stepwise document-level paired bootstrap 95\% CIs vs.\ the preceding step: 144M Std.$\to$Mirrored $-0.88\%$ ($-1.13\%$ to $-0.62\%$), Mirrored$\to$LoopExit $-0.52\%$ ($-0.74\%$ to $-0.29\%$); 370M Std.$\to$Mirrored $-0.11\%$ ($-0.33\%$ to $+0.11\%$), Mirrored$\to$LoopExit $-1.01\%$ ($-1.22\%$ to $-0.79\%$).}
\end{table}

\paragraph{Heterogeneous Baselines and Inference Schedules.}
Table~\ref{tab:het-baselines-370m} compares compute, KV use, and perplexity across architectures. Table~\ref{tab:app-het-details} gives per-task results. Within each seed, we vary the inference schedule on the same Loop-CED checkpoint. At $4{\to}8$, removing 128-token tail replay raises perplexity from 14.654 to 15.491 under last-round sharing and from 14.681 to 15.523 under per-round sharing. The latter retains 12.5\% global and 19.6\% total KV. In a paired evaluation on the same prompts, five-task mean accuracy is 57.44\% for Loop-CED $4{\to}8$ with last-round sharing and 58.57\% for LoopExit.

\newpage
\paragraph{KV-Sharing Baselines and Early-Exit Ablations.}
Original LPT~\citep{lpt}, matched-writer LPT, and pairwise CLA-2$\times$~\citep{cla} run all eight rounds during prefill (Table~\ref{tab:ablation-compare}). Original LPT cuts persistent KV by 67.5\% but raises validation perplexity by 0.62\%. Matched-writer LPT saves 38.6\% KV and lowers perplexity by 0.82\%. Keeping only the 64-token local window raises perplexity by 1.32\% over the standard loop. Shared round-4 KV alone halves both prefill compute and persistent KV with zero replay but trails LoopExit by 1.56\% in perplexity.

\paragraph{Short-Replay Error on Long Prompts.}
To measure short-replay error on long prompts, we compare Full and Exit on the same checkpoint at 2K and 4K (Table~\ref{tab:app-moe-replay}). We use 16 held-out documents from each of four domains, covering English web text, code, long-form English prose, and Chinese prose. For both MoEs, we teacher-force up to 256 fixed reference targets per document. For 51B, identical masks give 16,384 targets at 2K and 16,329 at 4K after masking 55 trailing targets at 4K. Paired document bootstrap 95\% intervals for relative PPL change are $[-0.017\%,+0.019\%]$ and $[-0.016\%,+0.084\%]$, respectively. Greedy decoding uses a ring buffer on 69B. At 4K, 51B greedy outputs match on the first token for all 64 documents and on all 32 tokens for 48.

\newpage
\paragraph{Core and Coda Sharing Ablations.}
Figure~\ref{fig:app-wiring} illustrates the primary wiring topologies evaluated in Table~\ref{tab:ablation-design}. For any late Core step $(r, i)$ ($r{\in}\{5,6,7,8\},\, i{\in}\{1,2\}$) in the 144M eight-round model ($R{=}8, C{=}2, b{=}4$), denote its distant KV source by $(g(r), \pi(i))$ (all paired with an identical $w{=}64$ local window): default same-layer deepest (\mbox{4-4-4-4}) sets $g(r){=}4,\, \pi(i){=}i$; cross-layer swap (swap) sets $g(r){=}4,\, \pi(i){=}3{-}i$; reversed (\mbox{4-3-2-1}) sets $g(r){=}9{-}r,\, \pi(i){=}i$; and stepped (\mbox{4-4-2-2}) sets $g(5){=}g(6){=}4,\, g(7){=}g(8){=}2,\, \pi(i){=}i$. Uniformly reading same-layer KV from the deepest writer lowers validation perplexity by 0.7\%--1.0\% relative to cross-layer swapping and stepped or reversed reads from shallower rounds at matched compute and cache (Table~\ref{tab:ablation-design}a).

For Coda layer $j{\in}\{1,2,3,4\}$ in the 370M four-layer Prelude/Coda model reading Prelude source $\mathrm{Pre}\,f(j)$, mirrored (default) uses $f(j){=}5{-}j$, deepest uses $f(j){=}4$, and forward uses $f(j){=}j$; the two exit-round Core controls in Table~\ref{tab:ablation-design}b reroute Coda to round-4 Core layers, with Core4 Deepest reading $\mathrm{Core}\,4.4$ and Core4 Forward reading $\mathrm{Core}\,4.j$, all five computing only the current token ($w_{\mathrm{coda}}{=}0$, zero Coda cache); Mirror (Prelude only) reads Prelude KV over $1{:}t$ directly under $f(j){=}5{-}j$ without replacing $s{=}t$ with its own projection; whereas Mirror + Coda-64 adds a $w_{\mathrm{coda}}{=}64$ local sliding window on top of $f(j){=}5{-}j$. The source of Coda history matters more than the precise layer pairing (Table~\ref{tab:ablation-design}b). Perplexity ranges from 14.343 to 14.361 across three mappings to Prelude layers and rises to 14.468--14.483 when Coda reads from round 4 of the Core. Removing the current-token projection or adding a 64-token Coda window raises perplexity by 0.92\% and 0.37\%, respectively, relative to the mirrored default.

\newpage
Table~\ref{tab:ablation-design}c compares all four combinations at 144M. Both mirrored Coda and shared Core routing lower mean validation perplexity regardless of whether the other is enabled. At 370M we compare three configurations in sequence. Mirrored Coda alone changes perplexity by $-0.11\%$ with a 95\% paired document bootstrap interval spanning zero. Adding shared Core routing lowers perplexity by 1.01\% relative to mirrored Coda alone and by 1.12\% relative to the standard loop.

\paragraph{Low-Cost CPT Retrofit.}
Table~\ref{tab:cpt-retrofit} reports continual-pretraining retrofits and budget-matched standard-loop controls from pretrained 144M and 370M checkpoints. Both arms train on fresh FineWeb-Edu tokens disjoint from all validation splits with a fresh optimizer and cosine decay from $2{\times}10^{-4}$ to $6{\times}10^{-5}$. The 10\% runs use 5\% warmup. The 10\% and 20\% endpoints use separate cosine-decay horizons.

\newpage\begin{table}[t]
\centering
\caption{Low-cost continual-pretraining (CPT) retrofit recovery curves from pretrained standard-loop checkpoints (two-seed means).}
\label{tab:cpt-retrofit}
\fontsize{6.8}{7.8}\selectfont\setlength{\tabcolsep}{1.8pt}
\renewcommand{\arraystretch}{0.89}
\begin{tabular*}{\columnwidth}{@{\extracolsep{\fill}}lrrrr@{}}
\toprule
 & \multicolumn{2}{c}{144M Loop (11.2B)} & \multicolumn{2}{c}{370M Loop (29.6B)} \\
\cmidrule(lr){2-3}\cmidrule(l){4-5}
CPT Variant / Budget &
\makecell[r]{Val\\PPL $\downarrow$}&
\makecell[r]{5-Task\\Avg.\ $\uparrow$}&
\makecell[r]{Val\\PPL $\downarrow$}&
\makecell[r]{5-Task\\Avg.\ $\uparrow$}\\
\midrule
0\% Standard Loop & 19.625 & 50.62\% & 14.505 & 57.90\% \\
\midrule
\multicolumn{5}{@{}l@{}}{\makebox[0pt][l]{\textbf{LoopExit + CPT (Early-Exit Retrofit)}}} \\
\midrule
1\% & 21.389 & 46.96\% & 14.809 & 56.62\% \\
2\% & 20.589 & 48.17\% & 14.379 & 57.80\% \\
5\% & 19.726 & 49.53\% & 13.859 & 58.41\% \\
10\% & 19.190 & 49.81\% & 13.440 & 59.36\% \\
20\% & --- & --- & 13.165 & 59.86\% \\
\midrule
 Ref: 10\% Std.\ Loop + CPT & 17.837 & 51.88\% & 12.886 & 60.52\% \\
Ref: 20\% Std.\ Loop + CPT & --- & --- & 12.737 & 60.71\% \\
Ref: From-Scratch LoopExit & 19.353 & 51.03\% & 14.343 & 58.66\% \\
\bottomrule
\end{tabular*}
\end{table}

Relative to the original checkpoint, validation perplexity initially rises at 1\% extra tokens and falls below its starting value by 2\% on 370M and 10\% on 144M. At 10\%, five-task accuracy exceeds the original checkpoint on 370M and trails by 0.81\,pp on 144M. Relative to continued training of the standard loop on the same token budget, perplexity remains 7.6\% higher at 144M and 4.3\% higher at 370M with 10\% extra tokens. At 20\%, the 370M gap is 3.4\%.

\begin{table}[!htb]
\centering
\caption{Primary validation perplexity across $n$ training seeds, reported as mean and sample standard deviation. $\Delta$ uses the ratio of unrounded means.}
\label{tab:seed-stability}
\scriptsize
\setlength{\tabcolsep}{1.5pt}
\begin{tabular*}{\columnwidth}{@{\extracolsep{\fill}}lcrrr@{}}
\toprule
 Size & $n$ & Standard & LoopExit Short & $\Delta$\\
\midrule
144M & 4 & $19.602\pm 0.137$ & $19.383\pm 0.039$ & $-1.12\%$\\
262M & 3 & $17.805\pm 0.056$ & $17.727\pm 0.021$ & $-0.44\%$\\
370M & 3 & $14.476\pm 0.074$ & $14.356\pm 0.030$ & $-0.83\%$\\
770M & 2 & $12.433\pm 0.006$ & $12.259\pm 0.003$ & $-1.39\%$\\
\bottomrule
\end{tabular*}
\end{table}

\paragraph{Stability Across Training Seeds.}
Table~\ref{tab:seed-stability} reports perplexity across seeds. In three-seed paired evaluations, five-task accuracy changed by $+0.01\pm0.56$\,pp at 262M and $+0.63\pm0.57$\,pp at 370M (mean and sample SD of paired differences). With these seeds fixed, 10,000 paired document bootstrap samples pooling negative log-likelihoods across seeds give 95\% intervals of $[-0.64\%,-0.25\%]$ and $[-1.02\%,-0.64\%]$ for relative PPL change. Separate four-seed evaluations under the native protocol give $+0.63$\,pp at 144M and $+0.02$\,pp at 418M, with 418M PPL down $0.36\%$ (two-seed results in Table~\ref{tab:untied-control}).
Both MoEs in Table~\ref{tab:moe-main} were pretrained once from scratch due to compute cost.

\FloatBarrier

\clearpage
  \captionsetup[table]{skip=4pt}
  \captionsetup[figure]{skip=4pt}
  \setlength{\textfloatsep}{10pt plus 2pt minus 2pt}
  \setlength{\floatsep}{8pt plus 2pt minus 2pt}
  \setlength{\dbltextfloatsep}{10pt plus 2pt minus 2pt}
\twocolumn[{%
\captionsetup[table]{skip=3pt}%
\section{Exit-Round Sweeps, Long-Context Scaling, Retrieval, and Mechanistic Analysis}%
\label{app:longctx}%
\par\vspace{3pt}%
\noindent\begin{minipage}{\textwidth}
\centering
\captionof{table}{4K--16K local window $w$ sweep on 144M (20L, two-seed held-out val; Figure~\ref{fig:scaling-boundaries}a, Table~\ref{tab:phase-sweep}).}
\label{tab:extensions}
\fontsize{6.3}{7.1}\selectfont\setlength{\tabcolsep}{2.2pt}\renewcommand{\arraystretch}{0.88}
\begin{tabular*}{\linewidth}{@{\extracolsep{\fill}}lrrrrrrr@{}}
\toprule
 Variant & $w/T$ & Decode PPL & 5-Task & vs.\ Std. & Err.\ ($h{=}w$) & Err.\ ($h{=}64$) & Save (Al./Ex.) \\
\midrule
4K $w{=}64$ & 1.7\% & 19.108 & 51.31 & $+$0.14\% & $+$0.002\% & $+$0.00\% & 49.3 / 47.0\% \\
4K $w{=}128$ & 3.3\% & 19.017 & 50.83 & $-$0.34\% & $+$0.003\% & $+$0.04\% & 48.7 / 44.0\% \\
4K $w{=}256$ & 6.7\% & 18.992 & 50.95 & $-$0.47\% & $+$0.011\% & $+$0.34\% & 47.3 / 38.0\% \\
4K $w{=}512$ & 13.3\% & 18.960 & 50.94 & $-$0.63\% & $+$0.018\% & $+$1.58\% & 44.7 / 26.3\% \\
\textbf{4K $w{=}1024$} & \textbf{26.7\%} & \textbf{18.930} & \textbf{51.22} & \textbf{$-$0.79\%} & \textbf{$+$0.014\%} & $+$4.86\% & \textbf{39.3} / 17.0\% \\
\addlinespace[2pt]
8K $w{=}64$ & 0.8\% & 18.702 & 50.99 & $-$0.43\% & $+$0.010\% & $+$0.01\% & 49.7 / 48.5\% \\
8K $w{=}128$ & 1.6\% & 18.553 & 50.75 & $-$1.22\% & $+$0.006\% & $+$0.06\% & 49.4 / 47.1\% \\
8K $w{=}256$ & 3.2\% & 18.572 & 51.08 & $-$1.12\% & $-$0.007\% & $+$0.33\% & 48.7 / 44.2\% \\
8K $w{=}512$ & 6.5\% & 18.553 & 51.11 & $-$1.22\% & $+$0.003\% & $+$1.07\% & 47.4 / 38.4\% \\
\textbf{8K $w{=}1024$} & \textbf{12.9\%} & \textbf{18.501} & \textbf{50.49} & \textbf{$-$1.50\%} & \textbf{$+$0.021\%} & $+$3.69\% & \textbf{44.8} / 26.9\% \\
\addlinespace[2pt]
16K $w{=}64$ & 0.4\% & 18.415 & 50.27 & $-$0.91\% & $+$0.002\% & $+$0.00\% & 49.8 / 49.3\% \\
16K $w{=}128$ & 0.8\% & 18.347 & 49.97 & $-$1.27\% & $+$0.006\% & $+$0.06\% & 49.7 / 48.6\% \\
16K $w{=}256$ & 1.6\% & 18.295 & 50.58 & $-$1.55\% & $+$0.013\% & $+$0.46\% & 49.4 / 47.1\% \\
\textbf{16K $w{=}512$} & \textbf{3.2\%} & \textbf{18.084} & \textbf{50.21} & \textbf{$-$2.69\%} & \textbf{$+$0.020\%} & $+$1.36\% & \textbf{48.7} / 44.3\% \\
16K $w{=}1024$ & 6.3\% & 18.195 & 50.52 & $-$2.09\% & $+$0.024\% & $+$4.33\% & 47.5 / 38.6\% \\
\bottomrule
\end{tabular*}
\par\vspace{3pt}\noindent\parbox{\linewidth}{\scriptsize Note: All rows report paired held-out validation decode PPL (standard-loop baselines: $19.081$, $18.783$, and $18.583$ at 4K $T{=}3{,}840$, 8K $T{=}7{,}936$, and 16K $T{=}16{,}128$). Both error columns measure relative PPL change from same-weight full prefill. Table~\ref{tab:phase-sweep} uses exact replay as its reference. Al./Ex.\ denote end-to-end prefill compute savings for aligned short replay ($h{=}w$) vs.\ exact replay.}
\end{minipage}
\par\vspace{5pt}%
\noindent\begin{minipage}{\textwidth}
\centering
\captionof{table}{Two-seed short-replay suffix audit ($h/w{\in}[1/16, 6]$) across 4K, 8K ($w{=}512$), and 16K ($w{=}1{,}024$; Figure~\ref{fig:scaling-boundaries}b).}
\label{tab:phase-sweep}
\fontsize{6.3}{7.1}\selectfont\setlength{\tabcolsep}{2.2pt}\renewcommand{\arraystretch}{0.88}
\begin{tabularx}{\linewidth}{@{}Xrrrrrrrrr@{}}
\toprule
 & \multicolumn{3}{c}{4K ($T{=}3{,}840, w{=}512$)} & \multicolumn{3}{c}{8K ($T{=}7{,}936, w{=}512$)} & \multicolumn{3}{c}{16K ($T{=}16{,}128, w{=}1{,}024$)} \\
\cmidrule(lr){2-4}\cmidrule(lr){5-7}\cmidrule(l){8-10}
Replay Schedule ($h/w$) & All Err. & F64 Err. & Save & All Err. & F64 Err. & Save & All Err. & F64 Err. & Save \\
\midrule
 Full-Length (Full) & $0.000\%$ & $0.000\%$ & 0.00\% & $-0.005\%$ & $-0.007\%$ & 0.00\% & $+0.001\%$ & $-0.010\%$ & 0.00\% \\
Exact Replay ($b{=}4$) & $0.000\%$ & $0.000\%$ & 26.32\% & $0.000\%$ & $0.000\%$ & 38.38\% & $0.000\%$ & $0.000\%$ & 38.57\% \\
\midrule
$h/w{=}1/16$ (32 / 64) & $+2.633\%$ & $+6.851\%$ & 49.66\% & $+1.802\%$ & $+4.590\%$ & 49.84\% & $+4.329\%$ & $+8.344\%$ & 49.84\% \\
$h/w{=}1/8$ (64 / 128) & $+1.575\%$ & $+3.593\%$ & 49.33\% & $+1.065\%$ & $+2.373\%$ & 49.68\% & $+2.588\%$ & $+4.444\%$ & 49.68\% \\
$h/w{=}1/4$ (128 / 256) & $+0.755\%$ & $+1.526\%$ & 48.66\% & $+0.495\%$ & $+0.990\%$ & 49.35\% & $+1.211\%$ & $+1.873\%$ & 49.36\% \\
$h/w{=}1/2$ (256 / 512) & $+0.246\%$ & $+0.448\%$ & 47.33\% & $+0.153\%$ & $+0.259\%$ & 48.71\% & $+0.353\%$ & $+0.546\%$ & 48.73\% \\
$h/w{=}3/4$ (384 / 768) & $+0.069\%$ & $+0.145\%$ & 46.00\% & $+0.028\%$ & $+0.049\%$ & 48.06\% & $+0.113\%$ & $+0.197\%$ & 48.09\% \\
\rowcolor{RowTint}
\textbf{Aligned $h{=}w$ (512 / 1,024)} & \textbf{$+0.018\%$} & \textbf{$+0.039\%$} & \textbf{44.66\%} & \textbf{$-0.002\%$} & \textbf{$+0.006\%$} & \textbf{47.42\%} & \textbf{$+0.025\%$} & \textbf{$+0.025\%$} & \textbf{47.46\%} \\
\midrule
$h/w{=}1.5$ (768 / 1,536) & $+0.002\%$ & $+0.003\%$ & 42.00\% & $-0.009\%$ & $-0.019\%$ & 46.13\% & $+0.008\%$ & $+0.002\%$ & 46.19\% \\
$h/w{=}2$ (1,024 / 2,048) & $+0.001\%$ & $+0.002\%$ & 39.33\% & $-0.007\%$ & $-0.005\%$ & 44.84\% & $-0.002\%$ & $-0.004\%$ & 44.92\% \\
$h/w{=}3$ (1,536 / 3,072) & $0.000\%$ & $+0.005\%$ & 34.00\% & $-0.006\%$ & $-0.012\%$ & 42.26\% & $+0.003\%$ & $-0.010\%$ & 42.38\% \\
$h/w{=}4$ (2,048 / 4,096) & $+0.002\%$ & $+0.002\%$ & 28.66\% & $-0.003\%$ & $0.000\%$ & 39.68\% & $+0.002\%$ & $-0.005\%$ & 39.84\% \\
$h/w{=}6$ (3,072 / 6,144) & $+0.001\%$ & $+0.001\%$ & 18.00\% & $-0.004\%$ & $-0.015\%$ & 34.51\% & $-0.002\%$ & $-0.007\%$ & 34.76\% \\
\bottomrule
\end{tabularx}
\par\vspace{3pt}\noindent\parbox{\linewidth}{\scriptsize Note: Parentheses show replay length $h$ for 4K/8K vs.\ 16K; All Err.\ and F64 Err.\ give relative PPL changes from Exact Replay over all targets and the first 64 targets, respectively (exact-replay all-target PPLs: $18.9568$, $18.5535$, and $18.1901$ at 4K, 8K, and 16K), each aggregated over two seeds on its held-out validation set.}
\end{minipage}
\par\vspace{4pt}%
}]
\newcommand{\RetrievalTimings}{\newpage\begin{table}[!t]
\centering
\caption{Mean 8K retrieval latency in ms.}
\label{tab:retrieval-time}
\scriptsize
\setlength{\tabcolsep}{1.35pt}
\begin{tabular*}{\columnwidth}{@{\extracolsep{\fill}}lrrrrr@{}}
\toprule
 Model & Std. & Full & Exit & Full/Exit & vs.\ Std. \\
\midrule
\multicolumn{6}{@{}l}{\textbf{All 88 far-prefix queries}}\\
51B KDA & 1,186.3 & 1,163.1 & 890.1 & 1.31$\times$ & $-$25.0\% \\
69B MLA (on) & 536.7 & 591.4 & 427.3 & 1.38$\times$ & $-$20.4\% \\
69B MLA (off) & 1,166.5 & 1,345.7 & 1,207.5 & 1.11$\times$ & $+$3.5\% \\
\midrule
\multicolumn{6}{@{}l}{\textbf{Single-needle subset, 32 queries}}\\
51B KDA & 1,032 & 1,020 & 739 & 1.38$\times$ & --- \\
69B MLA (on) & 477 & 531 & 367 & 1.45$\times$ & --- \\
\bottomrule
\end{tabular*}
\par\smallskip\noindent\parbox{\columnwidth}{\scriptsize Queries have equal weight and generation stops naturally. The 51B timings include greedy decoding and evaluation overhead. We time 69B streaming requests on dedicated GPUs with CUDA Graphs on or off, excluding scoring. The last column compares Exit with Standard Loop over all 88 queries. For 51B, mean latency falls by 24.6\% on the 85 queries with equal output lengths. For 69B, Exit and Standard Loop generate 23.64 and 20.41 tokens on average. With CUDA Graphs enabled, Exit saves 141.5\,ms to first token and spends 32.1\,ms more on subsequent decoding.}
\end{table}
}
\newcommand{\RetrievalScores}{%
  \twocolumn[{\noindent\begin{minipage}{\textwidth}\captionsetup{type=table}
\centering
\caption{Long-context retrieval and span copy. We report retrieval scores by task and length for both looped MoEs and two-seed means for span copy on 144M.}
\label{tab:app-retrieval-details}
\footnotesize\setlength{\tabcolsep}{2.2pt}\renewcommand{\arraystretch}{1.09}
\begin{tabular*}{\linewidth}{@{\extracolsep{\fill}}lrrrrrrrrrrrr@{}}
\toprule
\multicolumn{13}{@{}l}{\textbf{(a) Retrieval, question answering, and two-turn dialogue on 51B KDA and 69B MLA (\%, $h{=}512$)}} \\
\midrule
 & \multicolumn{2}{c}{S-NIAH} & \multicolumn{2}{c}{MK-NIAH} & \multicolumn{2}{c}{MV-NIAH} & \multicolumn{2}{c}{Far-QA} & 2-Turn & \multicolumn{2}{c}{Local Ctrl.} & Far Avg.\\
\cmidrule(lr){2-3}\cmidrule(lr){4-5}\cmidrule(lr){6-7}\cmidrule(lr){8-9}\cmidrule(lr){10-10}\cmidrule(lr){11-12}\cmidrule(l){13-13}
Model \& Mode & 4K & 8K & 4K & 8K & 4K & 8K & 4K & 8K & 4K & 4K & 8K & $N{=}192$\\
\midrule
51B KDA Std.\ Loop & 100 & 100 & 100 & 95.0 & 79.7 & 68.8 & 85.0 & 100 & 100 & 100 & 100 & \textbf{93.6} \\
51B KDA LoopExit (Full) & 100 & 100 & 100 & 90.0 & 70.3 & 65.6 & 92.5 & 85.0 & 100 & 100 & 100 & 91.3 \\
\textbf{51B KDA LoopExit (Exit)} & 100 & 100 & 100 & 90.0 & 70.3 & 62.5 & 87.5 & 85.0 & 100 & 100 & 100 & 90.5 \\
\addlinespace[2pt]
69B MLA Std.\ Loop & 100 & 100 & 100 & 95.0 & 48.4 & 50.0 & 95.0 & 96.0 & 100 & 100 & 100 & 90.1 \\
\addlinespace[2pt]
69B MLA LoopExit (Full) & 100 & 100 & 100 & 100 & 59.4 & 43.8 & 95.0 & 90.0 & 100 & 100 & 100 & \textbf{90.4} \\
\textbf{69B MLA LoopExit (Exit)} & 100 & 100 & 100 & 100 & 59.4 & 43.8 & 95.0 & 90.0 & 100 & 100 & 100 & \textbf{90.4} \\
\bottomrule
\end{tabular*}
\par\smallskip
\begin{tabular*}{\linewidth}{@{\extracolsep{\fill}}lrrrrrrrrr@{}}
\toprule
\multicolumn{10}{@{}l}{\textbf{(b) Span copy beyond the local window on the 144M eight-round model}} \\
\midrule
 Arm \& Window &
\makecell[r]{Core Skip\\4K/8K}&
\makecell[r]{4K Far\\NLL $\downarrow$}&
\makecell[r]{4K Far\\Top-1 $\uparrow$}&
\makecell[r]{4K Exact-4\\Match $\uparrow$}&
\makecell[r]{4K NLL\\Lift $\uparrow$}&
\makecell[r]{8K Far\\NLL $\downarrow$}&
\makecell[r]{8K Far\\Top-1 $\uparrow$}&
\makecell[r]{8K Exact-4\\Match $\uparrow$}&
\makecell[r]{8K NLL\\Lift $\uparrow$}\\
\midrule
 Standard Loop (Full) & 0.0 / 0.0\% & 2.644 & \textbf{53.6\%} & 11.8\% & $+$1.856 & 3.562 & 38.1\% & 4.2\% & $+$1.045 \\
\textbf{LoopExit $w{=}64$ (Short)} & \textbf{98.3 / 99.2\%} & 2.837 & 50.1\% & 7.6\% & $+$1.671 & 3.361 & 42.0\% & 5.2\% & $+$1.147 \\
LoopExit $w{=}256$ (Short) & 93.3 / 96.7\% & 2.850 & 49.7\% & 9.0\% & $+$1.664 & 3.385 & \textbf{42.9\%} & \textbf{11.5\%} & $+$1.192 \\
\textbf{LoopExit $w{=}512$ (Short)} & 86.7 / 93.3\% & 2.649 & 53.2\% & \textbf{13.2\%} & $+$1.819 & 3.388 & 42.4\% & 8.9\% & $+$1.207 \\
LoopExit $w{=}1024$ (Short) & 73.3 / 86.7\% & \textbf{2.591} & 53.3\% & 8.3\% & \textbf{$+$1.893} & \textbf{3.321} & \textbf{42.9\%} & 10.4\% & \textbf{$+$1.240} \\
\addlinespace[1pt]
Pure-SWA Ctrl $w{=}64$ & 0.0 / 0.0\% & 4.464 & 23.6\% & 0.0\% & $-$0.002 & 4.450 & 24.0\% & 0.0\% & $+$0.001 \\
Pure-SWA Ctrl $w{=}256$ & 0.0 / 0.0\% & 4.494 & 23.5\% & 0.0\% & $-$0.000 & 4.582 & 24.2\% & 0.0\% & $+$0.001 \\
Pure-SWA Ctrl $w{=}512$ & 0.0 / 0.0\% & 4.491 & 23.9\% & 0.0\% & $+$0.000 & 4.608 & 23.2\% & 0.0\% & $+$0.000 \\
Pure-SWA Ctrl $w{=}1024$ & 0.0 / 0.0\% & 4.521 & 24.4\% & 0.0\% & $+$0.000 & 4.658 & 22.5\% & 0.0\% & $+$0.002 \\
\bottomrule
\end{tabular*}
\par\vspace{2pt}\noindent\parbox{\linewidth}{\scriptsize(a) Each length includes 32 single-needle, 20 multi-key, 16 multi-value, and 20 grounded QA queries. The 4K set adds 16 two-turn queries. The far-prefix mean weights all 192 queries equally and excludes the 16 local controls. Multi-value retrieval scores the fraction of four target values recovered per query~\citep{ruler}. (b) $d_x$ denotes an insertion at $x\%$ of the prefix. We average over $d_{10}/d_{25}/d_{50}$ at 4K and also include $d_{75}$ at 8K. Lift measures the NLL reduction in nats relative to controls without the inserted span.}
\end{minipage}
\par\medskip}]}
\newcommand{\MechanismResults}{%
  \twocolumn[{\noindent\begin{minipage}{\textwidth}\captionsetup{type=figure}
  \centering
  \includegraphics[width=0.90\linewidth]{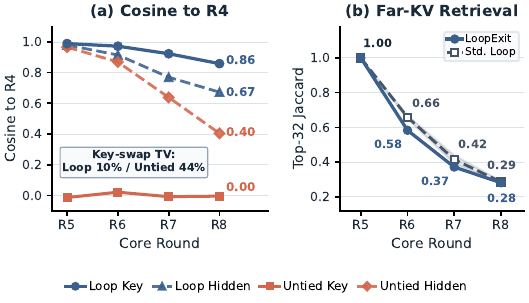}
  \caption{Mechanistic analysis on 144M models. (a) Cosine similarity of rounds 5--8 Keys (solid) and hidden states (dashed) to round 4 on standard looped and matched standard untied models, with key-swap attention total variation (TV). (b) Top-32 far-prefix attention overlap of rounds 5--8 vs.\ round 5 for LoopExit (shared round-4 KV) and Standard Loop (independent KV).}
  \label{fig:mechanisms}
\end{minipage}
\par\medskip}]%
  \begin{table}[t]
\centering
\caption{Exit-round $b$ sweep across recurrence configurations (iso-depth 20L plus 8L shallow control, 2K Primary Val, two-seed means; shaded rows mark midpoint exit $b{=}R/2$; standard-loop reference PPLs are 19.63, 18.43, 17.80, and 20.71, respectively).}
\label{tab:scaling-b-sweep}
\fontsize{6.3}{7.1}\selectfont\setlength{\tabcolsep}{2.0pt}
\renewcommand{\arraystretch}{0.90}
\begin{tabularx}{\columnwidth}{@{}Xlrrrr@{}}
\toprule
 Config & $b$ & Save (\%) & Val PPL $\downarrow$ & $\Delta$PPL (\%) & 5-Task (\%) $\uparrow$ \\
\midrule
$R{=}8, C{=}2$ (20L) & 1 & 77.5 & 19.88 & $+1.29$ & 50.6 \\
                     & 2 & 67.9 & 19.63 & $+0.04$ & 50.8 \\
                     & 3 & 58.2 & 19.44 & $-0.93$ & 51.2 \\
\rowcolor{RowTint}   & \textbf{4} & \textbf{48.6} & \textbf{19.35} & \textbf{$-1.39$} & \textbf{51.0} \\
                     & 6 & 29.3 & 19.38 & $-1.24$ & 51.2 \\
\addlinespace[0.5pt]\midrule
$R{=}4, C{=}4$ (20L) & 1 & 67.9 & 18.64 & $+1.16$ & 51.5 \\
\rowcolor{RowTint}   & \textbf{2} & \textbf{48.6} & \textbf{18.44} & \textbf{$+0.04$} & \textbf{52.4} \\
                     & 3 & 29.3 & 18.35 & $-0.42$ & 52.0 \\
\addlinespace[0.5pt]\midrule
\rowcolor{RowTint}\textbf{$R{=}2, C{=}8$ (20L)} & \textbf{1} & \textbf{48.6} & \textbf{17.73} & \textbf{$-0.44$} & \textbf{52.3} \\
\addlinespace[0.5pt]\midrule
\rowcolor{RowTint}\textbf{$R{=}2, C{=}2$ (8L)} & \textbf{1} & \textbf{49.1} & \textbf{20.95} & \textbf{$+1.15$} & \textbf{49.6} \\
\bottomrule
\end{tabularx}
\end{table}
}
\newcommand{\UntiedResults}{\newpage\begin{table}[t]
\centering
\caption{Matched-depth untied Transformer controls (2K Primary Val, $-48.6\%$ prefill compute and KV, two-seed means; arrows show changes relative to each architecture's own standard baseline).}
\label{tab:untied-control}
\fontsize{6.3}{7.1}\selectfont\setlength{\tabcolsep}{2.1pt}
\renewcommand{\arraystretch}{0.94}
\begin{tabularx}{\columnwidth}{@{}Xrrrr@{}}
\toprule
 Backbone &
Val PPL $\downarrow$ &
$\Delta$PPL &
5-Task $\uparrow$ &
$\Delta$5T \\
\midrule
\rowcolor{RowTint}
\textbf{20L Loop (144M)} & 19.63$\to$19.35 & \textbf{$-$1.39\%} & 50.6$\to$51.0 & \textbf{$+$0.41} \\
20L Untied (418M) & 17.00$\to$16.94 & $-$0.36\% & 53.5$\to$53.5 & $+$0.03 \\
\midrule
\rowcolor{RowTint}
\textbf{40L Loop (370M)} & 14.51$\to$14.34 & \textbf{$-$1.12\%} & 57.9$\to$58.7 & \textbf{$+$0.76} \\
40L Untied (1.21B) & 13.06$\to$12.93 & $-$0.99\% & 60.9$\to$61.1 & $+$0.23 \\
\bottomrule
\end{tabularx}
\end{table}
}
\paragraph{Local Window, Replay Length, and Exit Round.}
Figure~\ref{fig:scaling-boundaries}a and Table~\ref{tab:extensions} report local sliding-window sweeps on the 144M 20-layer backbone pretrained from scratch at 4K, 8K, and 16K. Keeping the 2K width of 64 tokens slightly degrades 4K perplexity and narrows 8K gains. Widening to $w{\in}[256,512]$ captures most of the gains. Further widening to 1,024 tokens adds little at 4K and 8K and increases replay cost. At 16K perplexity is lowest at $w{=}512$. Figure~\ref{fig:scaling-boundaries}b and Table~\ref{tab:phase-sweep} sweep the replay length from $h{=}w/16$ to $h{=}6w$ on fixed weights. Error generally grows as replay falls short of one window. At $h{=}w$, the absolute relative PPL error against exact replay stays within 0.025\%. Longer suffixes bring it below 0.01\% at the expense of prefill savings.

Table~\ref{tab:scaling-b-sweep} compares exit rounds across three 20-layer configurations and an 8-layer control. On $8{\times}2$, midpoint exit gives the lowest validation perplexity. On $4{\times}4$, delaying exit to round 3 lowers perplexity further but reduces prefill savings from 48.6\% to 29.3\%.

\newpage\begin{table}[!t]
\centering
\caption{Mean 8K retrieval latency in ms.}
\label{tab:retrieval-time}
\scriptsize
\setlength{\tabcolsep}{1.35pt}
\begin{tabular*}{\columnwidth}{@{\extracolsep{\fill}}lrrrrr@{}}
\toprule
 Model & Std. & Full & Exit & Full/Exit & vs.\ Std. \\
\midrule
\multicolumn{6}{@{}l}{\textbf{All 88 far-prefix queries}}\\
51B KDA & 1,186.3 & 1,163.1 & 890.1 & 1.31$\times$ & $-$25.0\% \\
69B MLA (on) & 536.7 & 591.4 & 427.3 & 1.38$\times$ & $-$20.4\% \\
69B MLA (off) & 1,166.5 & 1,345.7 & 1,207.5 & 1.11$\times$ & $+$3.5\% \\
\midrule
\multicolumn{6}{@{}l}{\textbf{Single-needle subset, 32 queries}}\\
51B KDA & 1,032 & 1,020 & 739 & 1.38$\times$ & --- \\
69B MLA (on) & 477 & 531 & 367 & 1.45$\times$ & --- \\
\bottomrule
\end{tabular*}
\par\smallskip\noindent\parbox{\columnwidth}{\scriptsize Queries have equal weight and generation stops naturally. The 51B timings include greedy decoding and evaluation overhead. We time 69B streaming requests on dedicated GPUs with CUDA Graphs on or off, excluding scoring. The last column compares Exit with Standard Loop over all 88 queries. For 51B, mean latency falls by 24.6\% on the 85 queries with equal output lengths. For 69B, Exit and Standard Loop generate 23.64 and 20.41 tokens on average. With CUDA Graphs enabled, Exit saves 141.5\,ms to first token and spends 32.1\,ms more on subsequent decoding.}
\end{table}

\paragraph{Retrieval and QA Beyond the Replay Window.}
To test whether the two looped MoEs can use evidence outside the replay window, we evaluate single-needle, multi-key, and multi-value retrieval and grounded QA at 4K and 8K, with an additional two-turn task at 4K (Table~\ref{tab:app-retrieval-details}a). Both MoEs use greedy decoding without retraining on prompts of 3,840 and 7,680 tokens, respectively. Table~\ref{tab:retrieval-time} reports 8K request latency.

  \twocolumn[{\noindent\begin{minipage}{\textwidth}\captionsetup{type=table}
\centering
\caption{Long-context retrieval and span copy. We report retrieval scores by task and length for both looped MoEs and two-seed means for span copy on 144M.}
\label{tab:app-retrieval-details}
\footnotesize\setlength{\tabcolsep}{2.2pt}\renewcommand{\arraystretch}{1.09}
\begin{tabular*}{\linewidth}{@{\extracolsep{\fill}}lrrrrrrrrrrrr@{}}
\toprule
\multicolumn{13}{@{}l}{\textbf{(a) Retrieval, question answering, and two-turn dialogue on 51B KDA and 69B MLA (\%, $h{=}512$)}} \\
\midrule
 & \multicolumn{2}{c}{S-NIAH} & \multicolumn{2}{c}{MK-NIAH} & \multicolumn{2}{c}{MV-NIAH} & \multicolumn{2}{c}{Far-QA} & 2-Turn & \multicolumn{2}{c}{Local Ctrl.} & Far Avg.\\
\cmidrule(lr){2-3}\cmidrule(lr){4-5}\cmidrule(lr){6-7}\cmidrule(lr){8-9}\cmidrule(lr){10-10}\cmidrule(lr){11-12}\cmidrule(l){13-13}
Model \& Mode & 4K & 8K & 4K & 8K & 4K & 8K & 4K & 8K & 4K & 4K & 8K & $N{=}192$\\
\midrule
51B KDA Std.\ Loop & 100 & 100 & 100 & 95.0 & 79.7 & 68.8 & 85.0 & 100 & 100 & 100 & 100 & \textbf{93.6} \\
51B KDA LoopExit (Full) & 100 & 100 & 100 & 90.0 & 70.3 & 65.6 & 92.5 & 85.0 & 100 & 100 & 100 & 91.3 \\
\textbf{51B KDA LoopExit (Exit)} & 100 & 100 & 100 & 90.0 & 70.3 & 62.5 & 87.5 & 85.0 & 100 & 100 & 100 & 90.5 \\
\addlinespace[2pt]
69B MLA Std.\ Loop & 100 & 100 & 100 & 95.0 & 48.4 & 50.0 & 95.0 & 96.0 & 100 & 100 & 100 & 90.1 \\
\addlinespace[2pt]
69B MLA LoopExit (Full) & 100 & 100 & 100 & 100 & 59.4 & 43.8 & 95.0 & 90.0 & 100 & 100 & 100 & \textbf{90.4} \\
\textbf{69B MLA LoopExit (Exit)} & 100 & 100 & 100 & 100 & 59.4 & 43.8 & 95.0 & 90.0 & 100 & 100 & 100 & \textbf{90.4} \\
\bottomrule
\end{tabular*}
\par\smallskip
\begin{tabular*}{\linewidth}{@{\extracolsep{\fill}}lrrrrrrrrr@{}}
\toprule
\multicolumn{10}{@{}l}{\textbf{(b) Span copy beyond the local window on the 144M eight-round model}} \\
\midrule
 Arm \& Window &
\makecell[r]{Core Skip\\4K/8K}&
\makecell[r]{4K Far\\NLL $\downarrow$}&
\makecell[r]{4K Far\\Top-1 $\uparrow$}&
\makecell[r]{4K Exact-4\\Match $\uparrow$}&
\makecell[r]{4K NLL\\Lift $\uparrow$}&
\makecell[r]{8K Far\\NLL $\downarrow$}&
\makecell[r]{8K Far\\Top-1 $\uparrow$}&
\makecell[r]{8K Exact-4\\Match $\uparrow$}&
\makecell[r]{8K NLL\\Lift $\uparrow$}\\
\midrule
 Standard Loop (Full) & 0.0 / 0.0\% & 2.644 & \textbf{53.6\%} & 11.8\% & $+$1.856 & 3.562 & 38.1\% & 4.2\% & $+$1.045 \\
\textbf{LoopExit $w{=}64$ (Short)} & \textbf{98.3 / 99.2\%} & 2.837 & 50.1\% & 7.6\% & $+$1.671 & 3.361 & 42.0\% & 5.2\% & $+$1.147 \\
LoopExit $w{=}256$ (Short) & 93.3 / 96.7\% & 2.850 & 49.7\% & 9.0\% & $+$1.664 & 3.385 & \textbf{42.9\%} & \textbf{11.5\%} & $+$1.192 \\
\textbf{LoopExit $w{=}512$ (Short)} & 86.7 / 93.3\% & 2.649 & 53.2\% & \textbf{13.2\%} & $+$1.819 & 3.388 & 42.4\% & 8.9\% & $+$1.207 \\
LoopExit $w{=}1024$ (Short) & 73.3 / 86.7\% & \textbf{2.591} & 53.3\% & 8.3\% & \textbf{$+$1.893} & \textbf{3.321} & \textbf{42.9\%} & 10.4\% & \textbf{$+$1.240} \\
\addlinespace[1pt]
Pure-SWA Ctrl $w{=}64$ & 0.0 / 0.0\% & 4.464 & 23.6\% & 0.0\% & $-$0.002 & 4.450 & 24.0\% & 0.0\% & $+$0.001 \\
Pure-SWA Ctrl $w{=}256$ & 0.0 / 0.0\% & 4.494 & 23.5\% & 0.0\% & $-$0.000 & 4.582 & 24.2\% & 0.0\% & $+$0.001 \\
Pure-SWA Ctrl $w{=}512$ & 0.0 / 0.0\% & 4.491 & 23.9\% & 0.0\% & $+$0.000 & 4.608 & 23.2\% & 0.0\% & $+$0.000 \\
Pure-SWA Ctrl $w{=}1024$ & 0.0 / 0.0\% & 4.521 & 24.4\% & 0.0\% & $+$0.000 & 4.658 & 22.5\% & 0.0\% & $+$0.002 \\
\bottomrule
\end{tabular*}
\par\vspace{2pt}\noindent\parbox{\linewidth}{\scriptsize(a) Each length includes 32 single-needle, 20 multi-key, 16 multi-value, and 20 grounded QA queries. The 4K set adds 16 two-turn queries. The far-prefix mean weights all 192 queries equally and excludes the 16 local controls. Multi-value retrieval scores the fraction of four target values recovered per query~\citep{ruler}. (b) $d_x$ denotes an insertion at $x\%$ of the prefix. We average over $d_{10}/d_{25}/d_{50}$ at 4K and also include $d_{75}$ at 8K. Lift measures the NLL reduction in nats relative to controls without the inserted span.}
\end{minipage}
\par\medskip}]
Grounded QA uses 40 SciQ questions~\citep{sciq}, 20 at each length, with supporting passages placed at 10\%, 25\%, 50\%, or 75\% of the prompt. We lowercase the first non-empty answer line, the first 120 characters of the raw output, and the reference. We replace characters outside ASCII letters, digits, and whitespace with spaces and collapse repeated whitespace. A non-empty normalized reference appearing as a substring of the normalized line scores 1. Otherwise we take the larger word-level F1 against the reference over the two excerpts, splitting on whitespace.

Full and Exit use the same LoopExit weights. Full processes the entire prompt at full depth and Exit replays the last 512 tokens. On 69B MLA, both modes use a 512-token local ring buffer and the same global KV read path. Scores match on all 192 queries and first-line answers match on 189. On 51B KDA, first-line answers match on 187 queries. Scores differ on one 4K grounded QA query and one 8K multi-value query.

\newpage
\paragraph{Span Copy Beyond the Local Window.}
To test whether the 144M model can reproduce distant text after early exit, we insert spans into 24 documents and use a four-token cue to elicit the next 16 tokens (Table~\ref{tab:app-retrieval-details}b). Top-1 measures token accuracy and Exact-4 requires all four initial tokens to match. All distant spans lie beyond even the widest window, $w{=}1{,}024$.

Here Pure-SWA applies a local mask to standard-loop weights at inference time. The Pure-SWA baseline in Table~\ref{tab:ablation-compare} is trained from scratch. Pure-SWA retains 89\%--93\% Top-1 accuracy at the local position $d_{95}$ for $w{\ge}256$ at 4K and $w{\ge}512$ at 8K. Beyond the window, Exact-4 falls to zero. At 4K, LoopExit reaches 49.7\%--53.3\% Top-1 beyond the window, below the standard loop's 53.6\%. At 8K it exceeds the standard loop across all four widths at 42.0\%--42.9\% versus 38.1\%. Absolute NLL differences between short replay and same-weight full prefill stay below 0.006\,nats across widths.

  \twocolumn[{\noindent\begin{minipage}{\textwidth}\captionsetup{type=figure}
  \centering
  \includegraphics[width=0.90\linewidth]{figures/mechanisms-en.pdf}
  \caption{Mechanistic analysis on 144M models. (a) Cosine similarity of rounds 5--8 Keys (solid) and hidden states (dashed) to round 4 on standard looped and matched standard untied models, with key-swap attention total variation (TV). (b) Top-32 far-prefix attention overlap of rounds 5--8 vs.\ round 5 for LoopExit (shared round-4 KV) and Standard Loop (independent KV).}
  \label{fig:mechanisms}
\end{minipage}
\par\medskip}]%
  \begin{table}[t]
\centering
\caption{Exit-round $b$ sweep across recurrence configurations (iso-depth 20L plus 8L shallow control, 2K Primary Val, two-seed means; shaded rows mark midpoint exit $b{=}R/2$; standard-loop reference PPLs are 19.63, 18.43, 17.80, and 20.71, respectively).}
\label{tab:scaling-b-sweep}
\fontsize{6.3}{7.1}\selectfont\setlength{\tabcolsep}{2.0pt}
\renewcommand{\arraystretch}{0.90}
\begin{tabularx}{\columnwidth}{@{}Xlrrrr@{}}
\toprule
 Config & $b$ & Save (\%) & Val PPL $\downarrow$ & $\Delta$PPL (\%) & 5-Task (\%) $\uparrow$ \\
\midrule
$R{=}8, C{=}2$ (20L) & 1 & 77.5 & 19.88 & $+1.29$ & 50.6 \\
                     & 2 & 67.9 & 19.63 & $+0.04$ & 50.8 \\
                     & 3 & 58.2 & 19.44 & $-0.93$ & 51.2 \\
\rowcolor{RowTint}   & \textbf{4} & \textbf{48.6} & \textbf{19.35} & \textbf{$-1.39$} & \textbf{51.0} \\
                     & 6 & 29.3 & 19.38 & $-1.24$ & 51.2 \\
\addlinespace[0.5pt]\midrule
$R{=}4, C{=}4$ (20L) & 1 & 67.9 & 18.64 & $+1.16$ & 51.5 \\
\rowcolor{RowTint}   & \textbf{2} & \textbf{48.6} & \textbf{18.44} & \textbf{$+0.04$} & \textbf{52.4} \\
                     & 3 & 29.3 & 18.35 & $-0.42$ & 52.0 \\
\addlinespace[0.5pt]\midrule
\rowcolor{RowTint}\textbf{$R{=}2, C{=}8$ (20L)} & \textbf{1} & \textbf{48.6} & \textbf{17.73} & \textbf{$-0.44$} & \textbf{52.3} \\
\addlinespace[0.5pt]\midrule
\rowcolor{RowTint}\textbf{$R{=}2, C{=}2$ (8L)} & \textbf{1} & \textbf{49.1} & \textbf{20.95} & \textbf{$+1.15$} & \textbf{49.6} \\
\bottomrule
\end{tabularx}
\end{table}

\paragraph{Cross-Round Retrieval and Weight-Untied Controls.}
All probes in Figure~\ref{fig:mechanisms} are evaluated on FineWeb-Edu validation documents using final pretrained weights. Cross-round Key shift (Figure~\ref{fig:mechanisms}a) evaluates rounds 5--8 of standard eight-round looped and matched-depth untied models (Seeds 1--2), measuring mean cosine similarity of hidden states and Keys relative to round 4. Cross-round dynamic retrieval over shared distant KV (Figure~\ref{fig:mechanisms}b) evaluates the trailing continuation segments of 32 validation documents ($8{,}224$ decode positions in total) on Seeds 1--2, measuring the Top-32 distant-attention Jaccard overlap (intersection size divided by union size) across rounds 5--8 relative to round 5. Hidden-state cosine similarity falls from 0.98 and 0.97 at round 5 to 0.67 and 0.40 at round 8 for looped and untied models, respectively.

\newpage\begin{table}[t]
\centering
\caption{Matched-depth untied Transformer controls (2K Primary Val, $-48.6\%$ prefill compute and KV, two-seed means; arrows show changes relative to each architecture's own standard baseline).}
\label{tab:untied-control}
\fontsize{6.3}{7.1}\selectfont\setlength{\tabcolsep}{2.1pt}
\renewcommand{\arraystretch}{0.94}
\begin{tabularx}{\columnwidth}{@{}Xrrrr@{}}
\toprule
 Backbone &
Val PPL $\downarrow$ &
$\Delta$PPL &
5-Task $\uparrow$ &
$\Delta$5T \\
\midrule
\rowcolor{RowTint}
\textbf{20L Loop (144M)} & 19.63$\to$19.35 & \textbf{$-$1.39\%} & 50.6$\to$51.0 & \textbf{$+$0.41} \\
20L Untied (418M) & 17.00$\to$16.94 & $-$0.36\% & 53.5$\to$53.5 & $+$0.03 \\
\midrule
\rowcolor{RowTint}
\textbf{40L Loop (370M)} & 14.51$\to$14.34 & \textbf{$-$1.12\%} & 57.9$\to$58.7 & \textbf{$+$0.76} \\
40L Untied (1.21B) & 13.06$\to$12.93 & $-$0.99\% & 60.9$\to$61.1 & $+$0.23 \\
\bottomrule
\end{tabularx}
\end{table}

To isolate the role of weight tying itself, we apply the identical early-exit KV routing to matched-depth 20-layer 418M and 40-layer 1.21B standard untied Transformers, training both standard baselines and early-exit controls from scratch (Table~\ref{tab:untied-control}). At 20 layers, validation perplexity falls by 1.39\% for the looped model and 0.36\% for the untied model; at 40 layers, the reductions are closer, at 1.12\% and 0.99\%, respectively.

\FloatBarrier
\clearpage

\newcommand{\MoEServingPanels}{%
\twocolumn[{%
\noindent\begin{minipage}{\textwidth}
\centering
\begin{minipage}{0.96\textwidth}
\centering
{\sffamily\bfseries\small
\makebox[.50\linewidth]{(a) 32K stage breakdown (TP=4)}%
\makebox[.50\linewidth]{(b) Fixed-VRAM capacity (370M, 8K)}\par}
\includegraphics[viewport=185 0 544.1 153.5,clip,width=\linewidth]{figures/hardware-en.pdf}
\end{minipage}
\captionsetup{type=figure}\caption{End-to-end GPU inference efficiency on trained models (1$\times$GPU for 370M; TP=4 for 51B/69B MoEs). (a) 32K stage-wise prefill breakdown comparing same-weight full-length (Full) vs.\ LoopExit execution. (b) Maximum OOM-free batch size and peak card-level decode throughput multipliers relative to the standard loop on 370M at 8K across 24--80\,GB total GPU VRAM caps, operating each model at its maximum OOM-free batch size.}
\label{fig:hardware}
\end{minipage}
\par\medskip
\noindent\begin{minipage}{\textwidth}
\centering
\captionof{table}{Complete end-to-end 4$\times$GPU serving benchmarks on trained large-scale 51B KDA MoE (2K--256K) and 69B MLA MoE (2K--128K) (TP=4, $w{=}512$, TTFT in ms/s).}
\label{tab:hw-70b}
\footnotesize\setlength{\tabcolsep}{1.45pt}
\renewcommand{\arraystretch}{1.05}
\begin{tabular*}{\linewidth}{@{\extracolsep{\fill}}lrrrrrrrr@{}}
\toprule
 Backbone \& Variant & 2K & 8K & 32K & 64K & 128K & 256K & Batch TTFT (8K, $B{=}32$) & Decode (4K, $B{=}64$, t/s) \\
\midrule
51B KDA Non-Loop (32L) & 214\,ms & 717\,ms & 2.95\,s & 6.13\,s & 13.21\,s & 30.30\,s & 23.27\,s & 1,330 \\
51B KDA Standard Loop & 229\,ms & 747\,ms & 3.07\,s & 6.43\,s & 13.88\,s & 31.71\,s & 24.13\,s & 1,586 \\
\textbf{51B KDA LoopExit ($b{=}1$)} & \textbf{193\,ms} & \textbf{454\,ms} & \textbf{1.65\,s} & \textbf{3.37\,s} & \textbf{7.18\,s} & \textbf{16.42\,s} & \textbf{14.72\,s (1.64$\times$)} & \textbf{1,641 (1.04$\times$)} \\
\midrule
69B MLA Non-Loop (28L) & 102\,ms & 401\,ms & 1.96\,s & 4.97\,s & 14.26\,s & --- & 12.28\,s & \textbf{4,103} \\
69B MLA Standard Loop & 104\,ms & 409\,ms & 2.00\,s & 5.06\,s & 14.42\,s & --- & 12.65\,s & 4,010 \\
\textbf{69B MLA LoopExit ($b{=}1$)} & \textbf{90\,ms} & \textbf{254\,ms} & \textbf{1.10\,s} & \textbf{2.69\,s} & \textbf{7.52\,s} & --- & \textbf{7.28\,s (1.74$\times$)} & 3,881 (0.97$\times$) \\
\bottomrule
\end{tabular*}
\par\vspace{3pt}\noindent\parbox{\linewidth}{\scriptsize All entries use 4 GPUs (TP=4, BF16). Ratios in parentheses are relative to the respective standard loops. The three 69B MLA configurations use controlled routing to match expert load. Table~\ref{tab:mla-learned-routing} reports single requests with learned routing. The accompanying text gives 51B chunked prefill at 64K and 69B batch latency with 64 output tokens.}
\end{minipage}
\par\smallskip
}]
}
\newcommand{\DecodePanels}{%
\twocolumn[{%
\noindent\begin{minipage}{\textwidth}
\centering
\captionof{table}{Single-GPU decode latency (TPOT) and throughput for dense looped models (144M, 370M, and 770M). Panel (a) uses the default fused KV writes. In panel (b), both models write KV before computing attention. We also compare throughput at nearly equal KV memory use at 128K (Section~\ref{sec:timing}).}
\label{tab:hw-serving}
\footnotesize
\setlength{\tabcolsep}{3.0pt}\renewcommand{\arraystretch}{1.17}
\begin{tabularx}{\linewidth}{@{}l>{\raggedright\arraybackslash\hsize=1.36\hsize}X>{\raggedleft\arraybackslash\hsize=0.91\hsize}X>{\raggedleft\arraybackslash\hsize=0.91\hsize}X>{\raggedleft\arraybackslash\hsize=0.91\hsize}X>{\raggedleft\arraybackslash\hsize=0.91\hsize}X@{}}
\toprule
 Model & Config ($B, T$) & \makecell[r]{Std.\ TPOT\\(ms)} & \makecell[r]{LoopExit TPOT\\(ms)} & \makecell[r]{Throughput ratio\\Exit/Std.} & \makecell[r]{LoopExit\\(tok/s)} \\
\midrule
\multicolumn{6}{@{}l@{}}{\textbf{(a) Default Fused KV Writes}} \\
\midrule
\multirow{4}{*}{144M Loop} & (1, 16K) & 3.99 & 3.55 & \textbf{1.12$\times$} & 282 \\
 & (8, 8K) & 9.23 & 7.60 & \textbf{1.21$\times$} & 1,052 \\
 & (64, 4K) & 32.97 & 30.24 & \textbf{1.09$\times$} & 2,116 \\
 & (96, 8K) & 81.67 & 81.29 & 1.00$\times$ & 1,181 \\
\addlinespace[1.5pt]
\multirow{4}{*}{370M Loop} & (1, 16K) & 9.90 & 8.62 & \textbf{1.15$\times$} & 116 \\
 & (8, 8K) & 23.38 & 18.73 & \textbf{1.25$\times$} & 427 \\
 & (64, 4K) & 86.26 & 79.90 & \textbf{1.08$\times$} & 801 \\
 & (96, 8K) & 203.78 & 201.63 & 1.01$\times$ & 476 \\
\addlinespace[1.5pt]
\multirow{3}{*}{770M Loop} & (1, 16K) & 18.09 & 15.67 & \textbf{1.15$\times$} & 64 \\
 & (4, 8K) & 27.31 & 22.74 & \textbf{1.20$\times$} & 176 \\
 & (1, 128K) & 76.19 & 58.91 & \textbf{1.29$\times$} & 17 \\
\midrule
\multicolumn{6}{@{}l@{}}{\textbf{(b) Separate KV Writes and Read-Only Attention for Both Models (128K, $w{=}512$)}} \\
\midrule
370M Loop & (1, 128K) & 24.74 & 26.26 & 0.94$\times$ & 38.1 \\
\rowcolor{RowTint}\textbf{370M Loop} & \textbf{(2, 128K, near-eq.\ KV)} & 24.74 ($B{=}1$) & 43.03 ($B{=}2$) & \textbf{1.15$\times$} & \textbf{46.5} \\
770M Loop & (1, 128K) & 33.45 & 35.04 & 0.95$\times$ & 28.5 \\
\bottomrule
\end{tabularx}
\par\vspace{3pt}\noindent\parbox{\linewidth}{\scriptsize All models use one GPU and BF16. The ratio is aggregate decode throughput for LoopExit divided by that for Standard Loop. At equal batch size it equals Standard Loop TPOT divided by LoopExit TPOT. (a) Persistent KV falls by 48.7\%--49.8\% with the default fused KV writes. (b) At a 130,816-token prefix, 370M Standard Loop ($B{=}1$) and LoopExit ($B{=}2$) use 20,440.0 and 20,504.1\,MiB of active KV memory, a 0.31\% difference, and achieve 40.4 and 46.5\,tok/s, respectively. Figure~\ref{fig:hardware}b{} reports concurrency and throughput under 24--80\,GB memory limits.}
\end{minipage}
\par\medskip
\noindent\begin{minipage}{\textwidth}
\centering
\captionof{table}{Median latency in ms for 69B MLA with learned routing, $B{=}1$, TP=4 and CUDA Graphs enabled. The last two columns per length give total request times for 32 and 64 output tokens.}
\label{tab:mla-learned-routing}
\small
\renewcommand{\arraystretch}{1.13}
\setlength{\tabcolsep}{2pt}
\begin{tabular*}{0.98\linewidth}{@{\extracolsep{\fill}}lrrrrrrrr@{}}
\toprule
& \multicolumn{4}{c}{4,096 input tokens} & \multicolumn{4}{c}{8,192 input tokens}\\
\cmidrule(lr){2-5}\cmidrule(lr){6-9}
Mode & TTFT & TPOT & 32 tokens & 64 tokens & TTFT & TPOT & 32 tokens & 64 tokens\\
\midrule
 Standard & 209.3 & 7.53 & 441.8 & 685.1 & 418.9 & 7.55 & 653.6 & 894.2\\
Full & 225.2 & 7.91 & 471.0 & 726.5 & 441.4 & 7.92 & 686.6 & 941.3\\
Exit & 149.5 & 7.85 & 392.4 & 643.8 & 262.7 & 7.89 & 507.6 & 760.1\\
\bottomrule
\end{tabular*}
\par\vspace{3pt}\noindent\parbox{0.98\linewidth}{\scriptsize We use fixed prompts and report the median of five runs per setting after warmup. We measure TTFT with one output token, TPOT with 64, and total latency in separate fixed-length requests.}
\end{minipage}
\par\smallskip
}]
}
\setcounter{dbltopnumber}{2}\setlength{\dblfloatsep}{8pt plus 2pt minus 2pt}\setlength{\dbltextfloatsep}{10pt plus 2pt minus 2pt}
\twocolumn[{%
\captionsetup[table]{skip=3pt}%
\section{Comprehensive GPU Benchmarks and Decode Throughput Details}%
\label{app:hardware}%
\par\smallskip
\noindent\begin{minipage}{\textwidth}
\centering
\captionof{table}{Single-GPU ($B{=}1, d{=}768$, 6 heads, $L{=}20, w{=}64$) end-to-end 2K--32K TTFT, 32K decode TPOT, and persistent KV footprint for six 144M KV-sharing and early-exit baselines in Table~\ref{tab:ablation-compare}.}
\label{tab:external-baselines}
\footnotesize\setlength{\tabcolsep}{2.6pt}
\renewcommand{\arraystretch}{1.06}
\begin{tabular*}{\linewidth}{@{\extracolsep{\fill}}lrrrrrrrr@{}}
\toprule
 & \multicolumn{4}{c}{1$\times$GPU TTFT (ms)} & & & & \\
\cmidrule(lr){2-5}
Method &
2K & 8K & 16K & 32K &
\makecell[r]{32K TTFT\\Speedup}&
\makecell[r]{32K TPOT\\(ms)} &
\makecell[r]{32K KV\\(MiB)} &
\makecell[r]{32K KV\\Saving}\\
\midrule
 Standard Loop & 14.3 & 58.0 & 162.1 & 503.6 & 1.00$\times$ & 5.88 & 1,920.0 & 0.0\% \\
Original LPT (R1+$w{=}64$)~\citep{lpt}& 15.5 & 61.3 & 167.2 & 511.4 & 0.98$\times$ & 6.32 & \textbf{578.6} & \textbf{$-$69.9\%} \\
Matched-Writer LPT (R4+$w{=}64$) & 15.0 & 59.9 & 165.2 & 508.3 & 0.99$\times$ & 5.81 & 1,153.5 & $-$39.9\% \\
CLA-2$\times$~\citep{cla} & 13.8 & 57.2 & 159.7 & 498.4 & 1.01$\times$ & 5.01 & 1,152.0 & $-$40.0\% \\
Pure SWA Exit (No R4 KV) & \textbf{8.4} & \textbf{30.3} & \textbf{82.6} & \textbf{252.6} & \textbf{1.99$\times$} & \textbf{4.77} & 961.5 & $-$49.9\% \\
\textbf{LoopExit ($b{=}4$, Short)} & 8.9 & 31.0 & 82.9 & 253.6 & \textbf{1.99$\times$} & 5.59 & 961.5 & $-$49.9\% \\
\bottomrule
\end{tabular*}
\par\vspace{4pt}\noindent\parbox{\linewidth}{\scriptsize The six configurations use the same 144M six-block backbone and BF16 setup. Pure SWA Exit decodes fastest at 32K, but validation perplexity rises by 1.32\% over the standard loop. LoopExit has the lowest validation perplexity among these six configurations (Table~\ref{tab:ablation-compare}).}
\end{minipage}
\par\medskip
\noindent\begin{minipage}{\textwidth}
\centering
\captionof{table}{End-to-end GPU prefill latency benchmarks comparing window-aligned short replay against each model's standard-loop baseline across batched 8K and single-request 128K settings; Group~A uses $w{=}256$ at 8K and $w{=}512$ at 128K, and Group~B uses $w{=}512$. The 69B MLA measurements use controlled routing.}
\label{tab:timing}
\footnotesize\setlength{\tabcolsep}{3.2pt}
\renewcommand{\arraystretch}{1.13}
\begin{tabular*}{\linewidth}{@{\extracolsep{\fill}}llrrr@{}}
\toprule
 Model &
Config ($B, T$) &
Std.\ TTFT &
LoopExit TTFT&
TTFT Gain \\
\midrule
\multicolumn{5}{l}{\textbf{A. Dense Looped Models (144M--770M, 1$\times$GPU)}} \\
\midrule
144M Loop & (4, 8K) / (1, 128K) & 213.6\,ms / 6.33\,s & 113.6\,ms / 3.19\,s & \textbf{1.88$\times$ / 1.98$\times$} \\
370M Loop & (4, 8K) / (1, 128K) & 608.6\,ms / 17.05\,s & 322.3\,ms / 8.64\,s & \textbf{1.89$\times$ / 1.97$\times$} \\
770M Loop & (4, 8K) / (1, 128K) & 1,230.1\,ms / 34.62\,s & 658.6\,ms / 17.75\,s & \textbf{1.87$\times$ / 1.95$\times$} \\
\midrule
\multicolumn{5}{l}{\textbf{B. Large-Scale Looped MoE Models (4$\times$GPU, TP=4)}} \\
\midrule
51B-A3.2B KDA MoE & (32, 8K) / (1, 128K) & 24.13\,s / 13.88\,s & 14.72\,s / 7.18\,s & \textbf{1.64$\times$ / 1.93$\times$} \\
69B-A4.4B MLA MoE & (32, 8K) / (1, 128K) & 12.65\,s / 14.42\,s & 7.28\,s / 7.52\,s & \textbf{1.74$\times$ / 1.92$\times$} \\
\bottomrule
\end{tabular*}

\end{minipage}
\par\medskip
}]
\paragraph{Hardware Setup and 144M Baseline Benchmarks.}
Dense benchmarks run in BF16 on a single NVIDIA H20 GPU using PyTorch, FlashAttention-2~\citep{flashattn2}, and Triton; 51B KDA and 69B MLA looped MoEs run on 4 H20 GPUs (TP=4, BF16). Table~\ref{tab:external-baselines} reports 2K--32K 1$\times$GPU TTFT, 32K decode TPOT, and persistent KV for six 144M configurations from Table~\ref{tab:ablation-compare}: non-exit KV sharing leaves 32K TTFT at $0.98$--$1.01\times$, whereas LoopExit reaches $1.99\times$ ($503.6{\to}253.6\,\mathrm{ms}$) and cuts 32K persistent KV by $49.9\%$ without decode slowdown ($5.59$ vs.\ $5.88\,\mathrm{ms}$, $1.05\times$). Adding a 64-token local Coda window on 144M/370M hurts validation quality while adding $+0.5\%$--$3.2\%$ TTFT overhead.

\newpage

\paragraph{Large-Scale 51B KDA and 69B MLA MoE Serving Benchmarks.}
Table~\ref{tab:hw-70b} reports single-request and batched serving timings on the trained 51B KDA and 69B MLA looped MoEs on four GPUs. We take the median of repeated synchronized CUDA-event timings after warmup, measuring pure-prefill TTFT and total batch latency with 64 output tokens separately. On 69B MLA, controlled routing matches expert load across the three models to isolate attention and cache overhead. With learned routing, LoopExit decode throughput at 4K with $B{=}64$ and 8K with $B{=}32$ changes from 3,881 and 2,464 to 3,743 and 2,319\,tokens/s, respectively.

\twocolumn[{%
\noindent\begin{minipage}{\textwidth}
\centering
\begin{minipage}{0.96\textwidth}
\centering
{\sffamily\bfseries\small
\makebox[.50\linewidth]{(a) 32K stage breakdown (TP=4)}%
\makebox[.50\linewidth]{(b) Fixed-VRAM capacity (370M, 8K)}\par}
\includegraphics[viewport=185 0 544.1 153.5,clip,width=\linewidth]{figures/hardware-en.pdf}
\end{minipage}
\captionsetup{type=figure}\caption{End-to-end GPU inference efficiency on trained models (1$\times$GPU for 370M; TP=4 for 51B/69B MoEs). (a) 32K stage-wise prefill breakdown comparing same-weight full-length (Full) vs.\ LoopExit execution. (b) Maximum OOM-free batch size and peak card-level decode throughput multipliers relative to the standard loop on 370M at 8K across 24--80\,GB total GPU VRAM caps, operating each model at its maximum OOM-free batch size.}
\label{fig:hardware}
\end{minipage}
\par\medskip
\noindent\begin{minipage}{\textwidth}
\centering
\captionof{table}{Complete end-to-end 4$\times$GPU serving benchmarks on trained large-scale 51B KDA MoE (2K--256K) and 69B MLA MoE (2K--128K) (TP=4, $w{=}512$, TTFT in ms/s).}
\label{tab:hw-70b}
\footnotesize\setlength{\tabcolsep}{1.45pt}
\renewcommand{\arraystretch}{1.05}
\begin{tabular*}{\linewidth}{@{\extracolsep{\fill}}lrrrrrrrr@{}}
\toprule
 Backbone \& Variant & 2K & 8K & 32K & 64K & 128K & 256K & Batch TTFT (8K, $B{=}32$) & Decode (4K, $B{=}64$, t/s) \\
\midrule
51B KDA Non-Loop (32L) & 214\,ms & 717\,ms & 2.95\,s & 6.13\,s & 13.21\,s & 30.30\,s & 23.27\,s & 1,330 \\
51B KDA Standard Loop & 229\,ms & 747\,ms & 3.07\,s & 6.43\,s & 13.88\,s & 31.71\,s & 24.13\,s & 1,586 \\
\textbf{51B KDA LoopExit ($b{=}1$)} & \textbf{193\,ms} & \textbf{454\,ms} & \textbf{1.65\,s} & \textbf{3.37\,s} & \textbf{7.18\,s} & \textbf{16.42\,s} & \textbf{14.72\,s (1.64$\times$)} & \textbf{1,641 (1.04$\times$)} \\
\midrule
69B MLA Non-Loop (28L) & 102\,ms & 401\,ms & 1.96\,s & 4.97\,s & 14.26\,s & --- & 12.28\,s & \textbf{4,103} \\
69B MLA Standard Loop & 104\,ms & 409\,ms & 2.00\,s & 5.06\,s & 14.42\,s & --- & 12.65\,s & 4,010 \\
\textbf{69B MLA LoopExit ($b{=}1$)} & \textbf{90\,ms} & \textbf{254\,ms} & \textbf{1.10\,s} & \textbf{2.69\,s} & \textbf{7.52\,s} & --- & \textbf{7.28\,s (1.74$\times$)} & 3,881 (0.97$\times$) \\
\bottomrule
\end{tabular*}
\par\vspace{3pt}\noindent\parbox{\linewidth}{\scriptsize All entries use 4 GPUs (TP=4, BF16). Ratios in parentheses are relative to the respective standard loops. The three 69B MLA configurations use controlled routing to match expert load. Table~\ref{tab:mla-learned-routing} reports single requests with learned routing. The accompanying text gives 51B chunked prefill at 64K and 69B batch latency with 64 output tokens.}
\end{minipage}
\par\smallskip
}]

On 51B KDA, TTFT speedup reaches $1.93\times$ at 256K. At 64K, chunked prefill holds at $1.91$--$1.92\times$ across 4K/8K/16K chunks ($7.02{\to}3.68\,\mathrm{s}$, $6.43{\to}3.37\,\mathrm{s}$, $6.22{\to}3.25\,\mathrm{s}$). Decode throughput exceeds the non-loop baseline by 23.4\% at 4K with $B{=}64$. At 8K with $B{=}32$, it exceeds the standard loop and non-loop baselines by 4.1\% and 14.7\%, respectively. At fixed weights and 32K, late Core and Coda time fall by 96.0\% and 95.8\%, respectively (Figure~\ref{fig:hardware}a).

\newpage

On 69B MLA, the same 32K comparison shows reductions of 93.8\% for late Core and 92.4\% for Coda, or 94.1\% for Coda excluding KV preparation. Under controlled routing, decode throughput at 8K with $B{=}64$ is $0.98\times$ that of the standard loop. End-to-end speedups for batches with 64 output tokens range from $1.56$ to $1.66\times$. With learned routing, single-request TTFT at 8K improves by $1.59\times$ over Standard Loop and $1.68\times$ over same-weight Full (Table~\ref{tab:mla-learned-routing}). Relative to Standard Loop, TPOT rises by 0.34\,ms and total latency falls by 22.3\% and 15.0\% for 32 and 64 generated tokens, respectively.

\twocolumn[{%
\noindent\begin{minipage}{\textwidth}
\centering
\captionof{table}{Single-GPU decode latency (TPOT) and throughput for dense looped models (144M, 370M, and 770M). Panel (a) uses the default fused KV writes. In panel (b), both models write KV before computing attention. We also compare throughput at nearly equal KV memory use at 128K (Section~\ref{sec:timing}).}
\label{tab:hw-serving}
\footnotesize
\setlength{\tabcolsep}{3.0pt}\renewcommand{\arraystretch}{1.17}
\begin{tabularx}{\linewidth}{@{}l>{\raggedright\arraybackslash\hsize=1.36\hsize}X>{\raggedleft\arraybackslash\hsize=0.91\hsize}X>{\raggedleft\arraybackslash\hsize=0.91\hsize}X>{\raggedleft\arraybackslash\hsize=0.91\hsize}X>{\raggedleft\arraybackslash\hsize=0.91\hsize}X@{}}
\toprule
 Model & Config ($B, T$) & \makecell[r]{Std.\ TPOT\\(ms)} & \makecell[r]{LoopExit TPOT\\(ms)} & \makecell[r]{Throughput ratio\\Exit/Std.} & \makecell[r]{LoopExit\\(tok/s)} \\
\midrule
\multicolumn{6}{@{}l@{}}{\textbf{(a) Default Fused KV Writes}} \\
\midrule
\multirow{4}{*}{144M Loop} & (1, 16K) & 3.99 & 3.55 & \textbf{1.12$\times$} & 282 \\
 & (8, 8K) & 9.23 & 7.60 & \textbf{1.21$\times$} & 1,052 \\
 & (64, 4K) & 32.97 & 30.24 & \textbf{1.09$\times$} & 2,116 \\
 & (96, 8K) & 81.67 & 81.29 & 1.00$\times$ & 1,181 \\
\addlinespace[1.5pt]
\multirow{4}{*}{370M Loop} & (1, 16K) & 9.90 & 8.62 & \textbf{1.15$\times$} & 116 \\
 & (8, 8K) & 23.38 & 18.73 & \textbf{1.25$\times$} & 427 \\
 & (64, 4K) & 86.26 & 79.90 & \textbf{1.08$\times$} & 801 \\
 & (96, 8K) & 203.78 & 201.63 & 1.01$\times$ & 476 \\
\addlinespace[1.5pt]
\multirow{3}{*}{770M Loop} & (1, 16K) & 18.09 & 15.67 & \textbf{1.15$\times$} & 64 \\
 & (4, 8K) & 27.31 & 22.74 & \textbf{1.20$\times$} & 176 \\
 & (1, 128K) & 76.19 & 58.91 & \textbf{1.29$\times$} & 17 \\
\midrule
\multicolumn{6}{@{}l@{}}{\textbf{(b) Separate KV Writes and Read-Only Attention for Both Models (128K, $w{=}512$)}} \\
\midrule
370M Loop & (1, 128K) & 24.74 & 26.26 & 0.94$\times$ & 38.1 \\
\rowcolor{RowTint}\textbf{370M Loop} & \textbf{(2, 128K, near-eq.\ KV)} & 24.74 ($B{=}1$) & 43.03 ($B{=}2$) & \textbf{1.15$\times$} & \textbf{46.5} \\
770M Loop & (1, 128K) & 33.45 & 35.04 & 0.95$\times$ & 28.5 \\
\bottomrule
\end{tabularx}
\par\vspace{3pt}\noindent\parbox{\linewidth}{\scriptsize All models use one GPU and BF16. The ratio is aggregate decode throughput for LoopExit divided by that for Standard Loop. At equal batch size it equals Standard Loop TPOT divided by LoopExit TPOT. (a) Persistent KV falls by 48.7\%--49.8\% with the default fused KV writes. (b) At a 130,816-token prefix, 370M Standard Loop ($B{=}1$) and LoopExit ($B{=}2$) use 20,440.0 and 20,504.1\,MiB of active KV memory, a 0.31\% difference, and achieve 40.4 and 46.5\,tok/s, respectively. Figure~\ref{fig:hardware}b{} reports concurrency and throughput under 24--80\,GB memory limits.}
\end{minipage}
\par\medskip
\noindent\begin{minipage}{\textwidth}
\centering
\captionof{table}{Median latency in ms for 69B MLA with learned routing, $B{=}1$, TP=4 and CUDA Graphs enabled. The last two columns per length give total request times for 32 and 64 output tokens.}
\label{tab:mla-learned-routing}
\small
\renewcommand{\arraystretch}{1.13}
\setlength{\tabcolsep}{2pt}
\begin{tabular*}{0.98\linewidth}{@{\extracolsep{\fill}}lrrrrrrrr@{}}
\toprule
& \multicolumn{4}{c}{4,096 input tokens} & \multicolumn{4}{c}{8,192 input tokens}\\
\cmidrule(lr){2-5}\cmidrule(lr){6-9}
Mode & TTFT & TPOT & 32 tokens & 64 tokens & TTFT & TPOT & 32 tokens & 64 tokens\\
\midrule
 Standard & 209.3 & 7.53 & 441.8 & 685.1 & 418.9 & 7.55 & 653.6 & 894.2\\
Full & 225.2 & 7.91 & 471.0 & 726.5 & 441.4 & 7.92 & 686.6 & 941.3\\
Exit & 149.5 & 7.85 & 392.4 & 643.8 & 262.7 & 7.89 & 507.6 & 760.1\\
\bottomrule
\end{tabular*}
\par\vspace{3pt}\noindent\parbox{0.98\linewidth}{\scriptsize We use fixed prompts and report the median of five runs per setting after warmup. We measure TTFT with one output token, TPOT with 64, and total latency in separate fixed-length requests.}
\end{minipage}
\par\smallskip
}]

\paragraph{Single-GPU Dense Decode Matrix.}
Table~\ref{tab:hw-serving}a reports single-GPU decode TPOT and throughput with the default fused KV writes. A single FlashAttention call updates the global KV cache and computes attention. At 8K and $B{=}96$, throughput is close to parity on 144M and 370M. At 128K and $B{=}1$, 770M reaches $1.29\times$. Layer-wise profiling shows that both models execute the same linear layers and FFNs. The standard loop updates the global KV cache at every unfolded layer, while LoopExit updates it only in the first half.

\newpage

In Table~\ref{tab:hw-serving}b, both models write new global KV entries to the cache before calling FlashAttention, which then reads the cache without modifying it. At 128K and $B{=}1$, TPOT rises by 6.2\% on 370M and 4.8\% on 770M. With a 130,816-token prefix, LoopExit serves two requests on 370M with 0.31\% more active KV memory than the standard loop uses for one, increasing aggregate decode throughput by a factor of $1.15$.

\FloatBarrier

\end{document}